\documentclass[letterpaper]{article} % DO NOT CHANGE THIS
\usepackage{aaai2027}  % DO NOT CHANGE THIS
\usepackage[hyphens]{url}  % DO NOT CHANGE THIS
\usepackage{graphicx} % DO NOT CHANGE THIS
\usepackage{natbib}  % DO NOT CHANGE THIS AND DO NOT ADD ANY OPTIONS TO IT
\usepackage{caption} % DO NOT CHANGE THIS AND DO NOT ADD ANY OPTIONS TO IT
\usepackage{algorithm}
\usepackage{algpseudocode}

\usepackage{newfloat}
\usepackage{listings}
\DeclareCaptionStyle{ruled}{labelfont=normalfont,labelsep=colon,strut=off} % DO NOT CHANGE THIS
\floatstyle{ruled}
\newfloat{listing}{tb}{lst}{}
\floatname{listing}{Listing}

\usepackage{booktabs}
\floatstyle{ruled}
\newfloat{listing}{tb}{lst}{}
\floatname{listing}{Listing}

\usepackage{booktabs}

\usepackage{tabularx}
\usepackage{array}
\usepackage{multirow}
\usepackage{enumitem}
\usepackage{xspace}
\usepackage{amsmath}
\usepackage{tikz}
\usepackage{textcomp}
\usepackage{url}
\usepackage{verbatim}
\usepackage{caption}
\usepackage[most]{tcolorbox}
\usepackage{xcolor}
\usepackage{enumitem}
\usepackage[framemethod=tikz]{mdframed}
\usepackage{calc}
\tcbuselibrary{skins}
\usepackage{amssymb}

\newmdenv[
    backgroundcolor=cyan!5,
    linecolor=black,
    linewidth=0.8pt,
    roundcorner=2pt,
    innertopmargin=8pt,
    innerbottommargin=6pt,
    innerleftmargin=6pt,
    innerrightmargin=6pt,
    skipabove=5pt,
    skipbelow=5pt,
    frametitle={\strut Listing 1: Fault Injection Workflow},
    frametitlebackgroundcolor=black,
    frametitlefont=\color{white}\bfseries,
    frametitlerule=true,
    frametitlerulewidth=0pt,
    topline=true
]{faultbox}

\newcolumntype{Y}{>{\centering\arraybackslash}X}

\newcommand{\fram}{FR-FP4\xspace}

\newcommand{\blue}[1]{{\color{black}#1}}

\title{\fram{}: Designing a Fault-Resilient FP4 Quantization for LLMs}

\author {
    Swastik Bhattacharya\textsuperscript{\rm 1}\corresponding,
    Dipali Jain\textsuperscript{\rm 2},
    Amisha Srivastava\textsuperscript{\rm 1},
    Shamik Kundu\textsuperscript{\rm 3},
    Sanjay Das\textsuperscript{\rm 4},
    Samit Shahnawaz Miftah\textsuperscript{\rm 5},
    Arnab Raha\textsuperscript{\rm3},
    Kanad Basu\textsuperscript{\rm 5}
}
\affiliations {
    \textsuperscript{\rm 1}University of Texas at Dallas, Richardson, TX, USA\\
    \textsuperscript{\rm 2}Coastal Carolina University, Conway, SC, USA\\
    \textsuperscript{\rm 3}Intel Research, Santa Clara, CA, USA\\
    \textsuperscript{\rm 4}Oak Ridge National Laboratory, Oak Ridge, TN, USA\\
    \textsuperscript{\rm 5}Rensselaer Polytechnic Institute, Troy, NY, USA\\
    SwastikBimal.Bhattacharya@utdallas.edu, djain@coastal.edu,
    Amisha.Srivastava@utdallas.edu, Shamik.Kundu@intel.com,
    Dass3@ornl.gov,
    miftas@rpi.edu,
    Arnab.Raha@intel.com,
    basuk@rpi.edu
}
\nocopyright
\begin{document}

\maketitle
\begin{abstract}
The rapid deployment of Large Language Models (LLMs) in safety-critical applications places stringent demands on memory efficiency, energy consumption, and reliability. Low-precision quantization, particularly 4-bit floating-point (FP4) formats, has emerged as an effective approach for reducing memory and computational costs while maintaining high model accuracy. However, the fault resilience of FP4-quantized LLMs remains largely unexplored. Existing mitigation techniques, such as Error-Correcting Codes (ECCs), incur substantial storage and energy overheads that diminish the benefits of FP4 quantization. In this work, we perform systematic bit-flip fault-injection experiments on models quantized using different FP4 quantization schemes to characterize their fault sensitivity. Guided by these findings, we propose \textbf{\fram{}}, a fault-tolerant FP4 quantization format that balances model accuracy, numerical fidelity, and fault resilience. Our results demonstrate that \textbf{\fram{}} effectively mitigates the impact of hardware faults without compromising the efficiency gains of low-precision quantization. Under faults affecting $3\%$ of scale values, models quantized using \textbf{\fram{}} achieve up to a $1.39\times$ lower $R_{ppl}$ than models quantized using FP4 with only E4M3 scales on LLaMA-3.1-8B. When faults affect $3\%$ of the weights, \textbf{\fram{}} achieves a $3.96\times$ lower $R_{ppl}$ than NVFP4 on LLaMA-3.1-8B.

\end{abstract}

% \keywords{Floating-point format, Fault-tolerant computing, Neural Networks}


\section{Introduction}
\label{sec:introduction}

Among modern Deep Neural Networks (DNNs), Large Language Models (LLMs) have emerged as a prominent family with strong text-generation capabilities~\cite{kaplan2020scaling}. They are increasingly being deployed in safety-critical domains, including healthcare and autonomous driving~\cite{liu2025application,wang2024empowering}. However, their rapidly growing parameter counts increase memory footprint, memory accesses, and inference power consumption~\cite{kaplan2020scaling}. When memory access latency exceeds computational throughput, the resulting memory wall further hinders efficient deployment~\cite{recasens2025mind,shi2025systematic}. Consequently, quantizing model parameters to lower precision has become a widely adopted strategy for addressing these constraints~\cite{wangoptimizing,husom2025sustainable}.

Quantization maps 32-bit floating-point (FP32) or 16-bit Brain Floating Point (BF16) parameters to lower-bit representations, reducing LLM memory and energy requirements~\cite{nagel2021white}. FP4 provides approximately $8\times$ lower memory usage than FP32 while retaining floating-point dynamic range~\cite{liu2023llm,rouhani2023microscaling}. Well-designed FP4 quantization schemes can achieve accuracy comparable to BF16~\cite{wangoptimizing}. Examples include MXFP4, standardized through the Open Compute Project Microscaling Formats Specification~\cite{rouhani2023microscaling}, and NVIDIA's NVFP4, which uses an 8-bit floating-point scale for finer quantization granularity~\cite{nvfp4}. Software libraries such as BitsAndBytes further support FP4 post-training quantization~\cite{dettmers2022gpt3,dettmers2023qlora}.

% \begin{figure}
% \centering
% \includegraphics[width=0.8\linewidth]{Figures/AIFault.drawio.png}
% \caption{Effect of Faults in Quantized Models.}
% \label{fig:motivation}
% \end{figure}

Despite its efficiency, the resilience of FP4-quantized models to hardware faults remains largely unexplored. Hardware faults may arise from radiation, device aging, manufacturing defects, or run-time glitches~\cite{dixit2021silent, zhang2017enabling, kundu2021toward}, and may be transient or permanent. Transient faults disrupt individual inferences~\cite{dixit2021silent}, whereas permanent faults persist across executions and cause systematic errors~\cite{kundu2021toward}. Faults in AI memory systems and accelerators can silently corrupt the model parameters for computations and their effects propagate across model layers.%Figure~\ref{fig:motivation} illustrates how faults in the memory storing quantized parameters can silently corrupt values and propagate across model layers. 
This is particularly concerning in safety-critical applications, where even small deviations can violate functional safety constraints and lead to catastrophic outcomes~\cite{ahmadilivani2024systematic}. The risk is amplified in FP4 because a single-bit fault can affect a larger fraction of the encoded value's dynamic range, motivating fault-mitigation mechanisms such as ECC~\cite{he2023understanding}.

Existing ECC techniques for floating-point computation primarily target FP32--FP8, leaving FP4 largely unexplored. Lower-precision representations are inherently more vulnerable to soft errors~\cite{ibrahim2020soft}. Methods such as FTApprox~\cite{wang2021ftapprox} and SERA-Float~\cite{mishra2025sera} protect formats only down to FP8. However, applying standard Hamming codes to each FP4 weight requires at least three additional bits, increasing storage by $\approx75\%$. This overhead substantially negates the memory and energy benefits that motivate FP4 quantization~\cite{nagel2021white}.

To the best of our knowledge, this is the first study to jointly characterize FP4 weight format, scale format, and group size for LLM inference under faults affecting model parameters. These observations motivate to construct an outlier-aware mixed-scale, mixed-group FP4 representation. Our primary contributions are:

% To the best of our knowledge, no prior work has systematically characterized faults in FP4-quantized LLMs or proposed a fault-tolerant FP4 quantization scheme. Our primary contributions are: %We address this gap through a systematic fault study and propose \textbf{\fram{}}, a fault-tolerant FP4 quantization scheme that jointly preserves model accuracy and fault resilience. 

\begin{itemize}[label=-,topsep=0pt,noitemsep]

\item We present the first systematic fault characterization of FP4 quantization, revealing how weight formats, group sizes, and scale representations affect LLM resilience.

% \item We propose \textbf{\fram{}}, a fault-tolerant FP4 scheme that uses an outlier-aware mixed-scale representation to improve robustness over naive FP4 quantization.

\item We propose \textbf{\fram{}}, an FP4 scheme that jointly assigns scale precision and group size as per outlier-row structure to improve fault resilience over naive FP4 quantization.

\item We show that \textbf{\fram{}} improves the resilience of LLMs to hardware faults, reducing the $R_{ppl}$ of LLaMA-3.1-8B by up to $3.44\times$ under $3\%$ weight faults and by $1.39\times$ under $3\%$ scale faults compared with E4M3-scaled FP4.

\item We demonstrate that \textbf{\fram{}} generalizes to VLMs, achieving $R_{acc}$ of $0.55$ on VQAv2 with LLaVA-1.5-7B when faults affect $6\%$ of the scales. This translates to $41.74\%$ model accuracy on the VQAv2 dataset.

\end{itemize}

The paper is organized as follows. Section~\ref{sec:background} provides the background on FP4 quantization and motivates the need for fault-resilient FP4 representations. Section~\ref{sec:fault_model} describes the hardware fault model and the fault characterization methodology. Section~\ref{sec:quant_decisions} presents a systematic analysis of the impact of weight formats, scale representations, and group sizes on fault resilience. Guided by these findings, Section~\ref{sec:resfp4} introduces the proposed \fram{} quantization scheme. Section~\ref{eval} evaluates \fram{} in terms of fault resilience, model accuracy, and storage overhead, along with ablation studies and comparisons with existing approaches. Finally, Section~\ref{sec:conclusion} concludes the paper.

\section{Background and Motivation}
\label{sec:background}

\iffalse
\begin{itemize}
    \item FP4 Quantization (decouple grouped and ungrouped).
    \item Summarize most common FP4 quantization (table needed).
    \item FP4 Quantization and hardware.
\end{itemize}
\fi

\subsection{FP4 Quantization} 
\label{subsec:fp4_quant}

FP4 quantization reduces DNN inference memory and computation by representing weights with 4-bit floating-point values~\cite{liu2023llm}. To account for the wide dynamic range of LLM weights, grouped quantization partitions weights into groups of size $G$, each sharing a scale. This limits the influence of large outliers but increases scale-storage overhead~\cite{dettmers2022gpt3}. Grouped FP4 schemes are thus characterized by their weight format, scale format, and group size. These jointly determine precision, dynamic range, storage, and hardware efficiency. For example, NVFP4 uses E2M1 weights, E4M3 scales, and $G=16$~\cite{nvfp4}; MXFP4 uses E2M1 weights, power-of-two E8M0 scales, and $G=32$~\cite{rouhani2023microscaling}; and BitsAndBytes FP4 uses FP32 scales with configurable group sizes~\cite{dettmers2022gpt3}. We thus analyze how these three attributes affect fault resilience in grouped quantization. Additional details are in Appendix~\ref{app:fp4_formats}.

\subsection{\blue{Why Fault-Resilient FP4 Quantization?}}

\begin{figure}[t]
    \centering
    \includegraphics[width=1\linewidth]{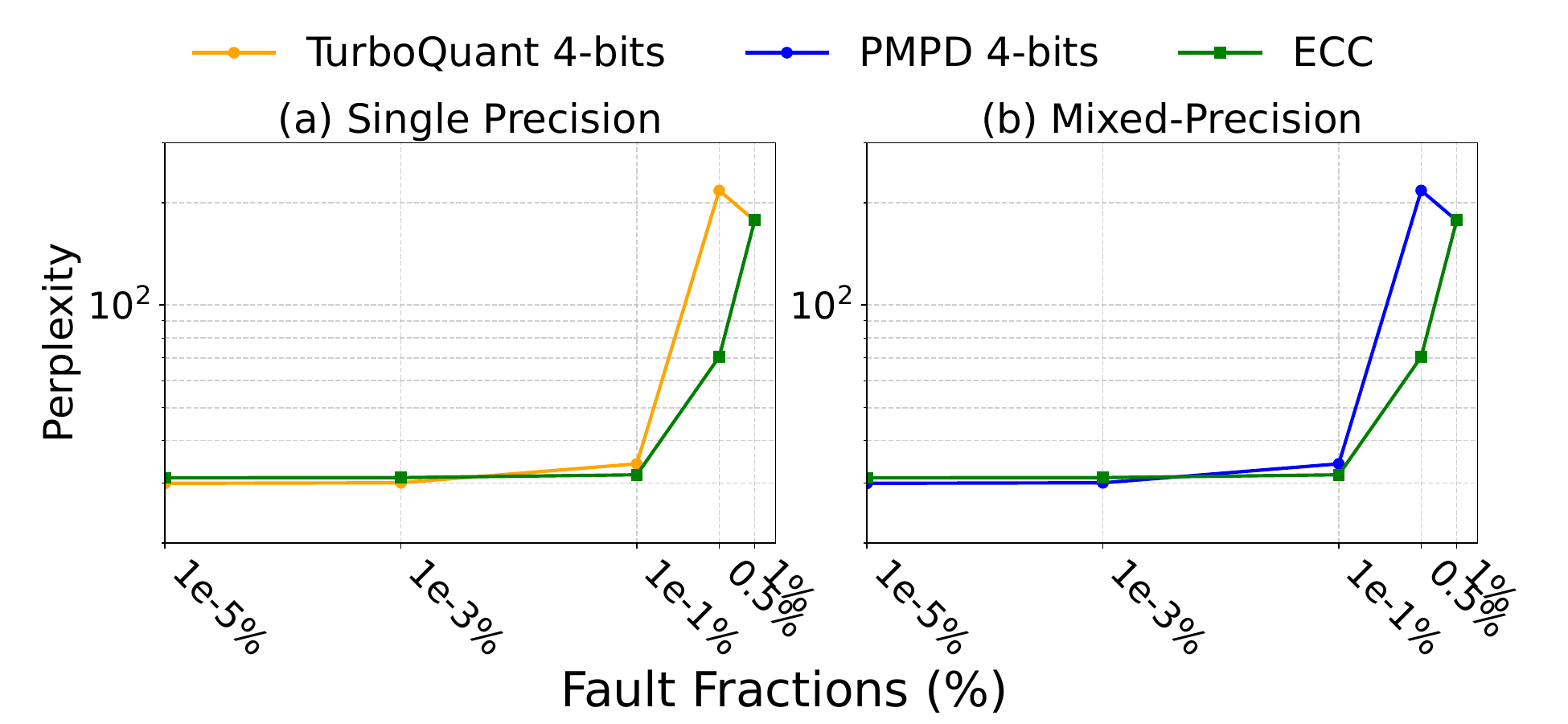}
    \caption{Perplexity of Qwen3-0.6B v/s ECC-protected FP4.}
    \label{fig:quant_motivation}
\end{figure}

\blue{
Although FP4 quantization improves AI-system efficiency, existing single- and mixed-precision methods are not designed for fault resilience. Single-precision schemes such as MXFP4, NVFP4, and TurboQuant employ fixed weight formats, scale formats, and group sizes~\cite{zandieh2026turboquant}, whereas mixed-precision methods vary weight, activation, layer, or decoding precision. ATOM preserves selected outliers at higher precision~\cite{atom}, while PMPD and FlexQuant dynamically adjust inference precision~\cite{pmpd,flexquant}. Figure~\ref{fig:quant_motivation} compares the maximum WikiText perplexity over 10 trials (capturing worst-case degradation) of TurboQuant, PMPD, and 32-bit-word Hamming-based SECDED for Qwen3-0.6B-Base under MSB weight faults, with eight FP4 weights packed per word. At a $0.5\%$ fault fraction, TurboQuant and PMPD reach perplexities of $220.86$ and $217.94$, respectively, compared with $70.45$ for SECDED, despite PMPD being configured to maintain fault-free perplexity below $30$. These results motivate a systematic study of weight formats, scale formats, and group sizes for fault-resilient FP4 quantization.
}

\section{Fault Model}
\label{sec:fault_model}
% \blue{In this section, we first define a fault model based on the fault sources described in Section~\ref{sec:introduction}. Subsequently, we present our methodology to perform the fault resilience characterization.}

\subsection{\blue{Hardware Fault Model}}
\label{subsec:fault_model}

\begin{figure}[b]
    \centering
    \includegraphics[width=1\linewidth]{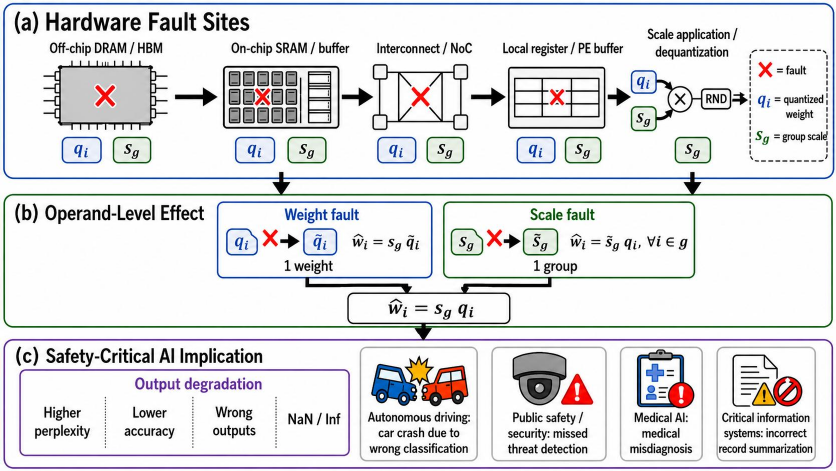}
    \caption{Hardware fault sites and their effects on FP4 weight codes and group-wise scales during inference.}
    \label{fig:fault_locations}
\end{figure}

\blue{
Hardware faults in AI accelerators may arise from aging, latent defects, single-event upsets, or voltage fluctuations~\cite{reagen2018ares,kundu2021toward,chaudhuri2018analysis,sun2024neuralfuse}. During LLM inference, linear layers are executed as tiled General Matrix Multiplications (GEMMs) during prefill and as matrix-vector or small-batch GEMMs during decoding. As illustrated in Figure~\ref{fig:fault_locations}, FP4 weight codes $q_i$ and group-wise scales $s_g$ are fetched from DRAM/HBM, buffered in on-chip SRAM and local registers, and transferred through the interconnect to the processing elements. Faults in these structures may corrupt either operand before computation. In the datapath, the scale-application logic combines $q_i$ and $s_g$ by reconstructing weights before the MAC operation or by scaling group-level partial sums. Faults in the multiplier, exponent-alignment, normalization, or rounding logic can therefore corrupt reconstructed weights or scaled outputs. A fault in $q_i$ directly perturbs one weight, whereas a fault in $s_g$ affects all weights in group $g$. These errors can propagate through matrix-multiplication outputs and subsequent layers, causing numerical failures, incorrect predictions, or safety-critical system failures. We therefore abstract these hardware manifestations as bit flips in weight or scale operands~\cite{chaudhuri2018analysis,bhattacharya2025safecim,zheng2025save}, with one bit flipped in each selected operand following common resilience-evaluation practice~\cite{chang2018hamartia}.}

\begin{figure}[t]
    \centering
    \includegraphics[width=1\linewidth]{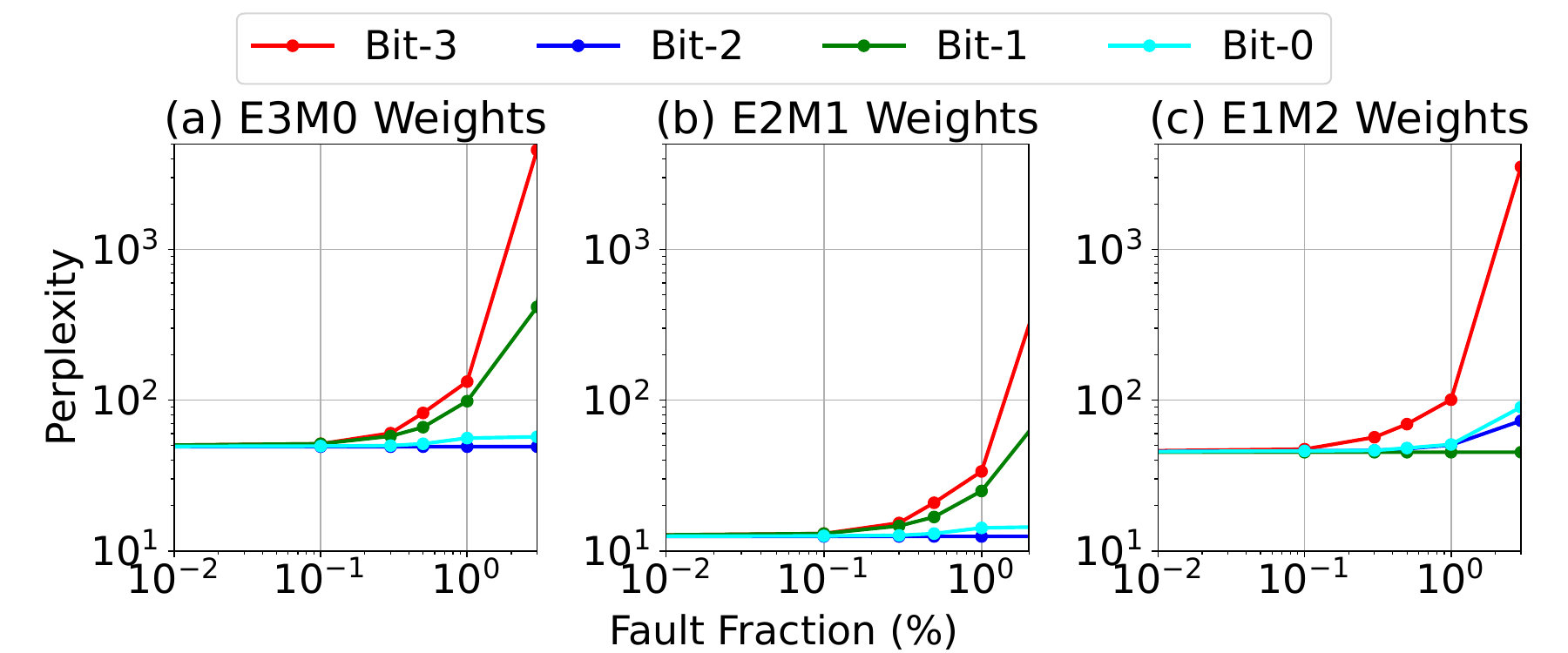}
    \caption{Effect of faults in MSB v/s other bits in FP4 weights.}
    \label{fig:msb_faults}
\end{figure}

\blue{
Based on this operand-level abstraction, we uniformly sample fault locations from the selected model parameters and target the MSB as a worst-case silent-data-corruption stress test. For E3M0, E2M1, and E1M2 weights and signed FP32, FP16, and E4M3 scales, the MSB is the sign bit; flipping it reverses the operand sign while typically preserving finite execution. In contrast, exponent-bit injections over more than 50 trials produced NaN/Inf values in over $70\%$ of trials across Qwen3-0.6B, LLaMA-3.1-8B, and Phi3-medium-4k, yielding detectable numerical failures, while mantissa faults generally caused smaller perturbations~\cite{bhattacharya2025safecim}. E8M0 is treated separately because its unsigned MSB is an exponent bit, whose corruption can cause exponential scale changes or NaN/Inf values. Figure~\ref{fig:msb_faults} confirms that Bit~3 causes the largest perplexity increase across the evaluated FP4 weight formats. We preserve the native signed FP32, FP16, and E4M3 scale encodings used by existing FP4 schemes; unsigned scales or forced-positive dequantization would require changes to the quantization format and inference pipeline and are beyond the scope of this work.
}

\label{subsec:methodology}

\subsection{\blue{Fault Characterization Workflow}}
\label{subsec:workflow}

\blue{
Listing~1 summarizes the workflow used to evaluate the fault resilience of FP4 quantization. The inputs are the model $\mathbf{M}$, dataset $\mathbf{D}$, and fault target $\mathbf{T_{fault}}$. We evaluate combinations of weight formats $\mathbf{W}$, scale formats $\mathbf{S}$, group sizes $\mathbf{G}$, and fault fractions $\mathbf{F}$. For each target,
\[
f=\frac{N_f}{N_{\mathrm{total}}},
\qquad
N_f=\left\lfloor fN_{\mathrm{total}}\right\rfloor,
\]
where $N_{\mathrm{total}}=N_W$ for weight faults and $N_{\mathrm{total}}=N_S$ for scale faults. Thus, $f$ denotes the fraction of target elements that are corrupted. For scale faults, let $G_k$ denote the number of weights sharing scale $k$, with $\sum_{k=1}^{N_S}G_k=N_W$. Uniformly sampling a fraction $f$ of the scales gives
\[
\mathbb{E}[N_{\mathrm{affected}}]
=
f\sum_{k=1}^{N_S}G_k
=
fN_W,
\]
showing that the expected fraction of affected weights remains $f$, independent of the number of scales or group-sizes.}

\blue{
For each configuration, the model is quantized to obtain $\mathbf{M_q}$, after which $\mathrm{SampleRandom}$ uniformly selects $N_f$ target locations. The $\mathrm{InjectFault}$ step applies a logical XOR with an MSB mask to produce $\mathbf{M_{faulty}}$, whose perplexity is evaluated on $\mathbf{D}$. The procedure is repeated over 10 independent trials, and the mean $\mu_{ppl}$ and standard deviation $\sigma_{ppl}$ are recorded. Using the aforementioned fault fraction enables consistent comparison over different formats and groups.}

\blue{
We consider two fault targets---quantized weights and scaling factors---representing operand corruption that may arise while values are stored or transferred through DRAM/HBM, SRAM, interconnects, and local buffers, or processed by scale-application/dequantization units before MAC execution. Weight faults are evaluated for E3M0, E2M1, and E1M2, where an MSB flip produces an error determined by the representable dynamic range. Scale faults are evaluated for FP32, FP16, E4M3, and E8M0. In signed FP32, FP16, and E4M3, an MSB flip reverses the scale sign and introduces a bounded error proportional to its magnitude; in unsigned E8M0, it modifies the exponent and may cause exponential changes, overflow, or NaN/Inf values~\cite{kahan1996ieee,rouhani2023microscaling}. Finally, we vary the group size to evaluate its effect of granularity on fault resilience.
}

\begin{faultbox}

\noindent\textbf{Input:} model $\mathbf{M}$, dataset $\mathbf{D}$, fault target $\mathbf{T_{\text{fault}}}$

\noindent\textbf{Initialize:}
$\mathbf{W} \gets \{\text{E3M0}, \text{E2M1}, \text{E1M2}\}$, \\
$\mathbf{S} \gets \{\text{FP32}, \text{E8M0}, \text{E4M3}, \text{FP16}\}$, \\
$\mathbf{G} \gets \{16, 32, 64, 128\}$, \\
$\mathbf{F} \gets \{10^{-7}, \ldots, 10^{-2}\}$

\noindent{\ttfamily\small
\begin{tabular}{r l}
1  & for $\forall$ $\{f, g, S_{\mathrm{fmt}}, W_{\mathrm{fmt}}\} \in \mathbf{F} \times \mathbf{G} \times \mathbf{S} \times \mathbf{W}$ do \\
2  & \quad perplexities $\gets [\,]$ \\
3  & \quad for trial $= 1$ to $10$ do \\
4  & \quad\quad $\mathbf{M_q} \gets \mathrm{Quantize}(\mathbf{M}, g, S_{\mathrm{fmt}}, W_{\mathrm{fmt}})$ \\
5  & \quad\quad $N_{\mathrm{total}} \gets \mathrm{NumElements}(M_q, T_{\mathrm{fault}})$ \\
6  & \quad\quad $N_f \gets \lfloor f \cdot N_{\mathrm{total}} \rfloor$ \\
7  & \quad\quad $\mathrm{idx\_set} \gets \mathrm{SampleRandom}(N_{\mathrm{total}}, N_f, T_{\mathrm{fault}})$ \\
8  & \quad\quad $\mathbf{M_{\mathrm{faulty}}} \gets \mathrm{InjectFault}(\mathbf{M_q}, T_{\mathrm{fault}}, \mathrm{idx\_set})$ \\
9  & \quad\quad $\mathrm{ppl} \gets \mathrm{ComputePerplexity}(\mathbf{M_{\mathrm{faulty}}}, D)$ \\
10 & \quad\quad append(perplexities, ppl) \\
11 & \quad $\mu_{\mathrm{ppl}} \gets \mathrm{Mean}(\mathrm{perplexities})$ \\
12 & \quad $\sigma_{\mathrm{ppl}} \gets \mathrm{Std}(\mathrm{perplexities})$ \\
13 & \quad $\mathrm{RecordResult}(f, g, S_{\mathrm{fmt}}, W_{\mathrm{fmt}}, \mu_{\mathrm{ppl}}, \sigma_{\mathrm{ppl}})$ \\
\end{tabular}
}

\end{faultbox}

\section{Fault Characterization Outcomes} \label{sec:quant_decisions} Using the fault-injection workflow described in Section~\ref{subsec:methodology}, we independently analyze the effects of the FP4 weight format, group size, and scale format on fault resilience. %This characterization identifies the quantization choices that minimize model degradation under hardware faults. 

\subsection{Evaluation Setup} \label{subsec:fault_setup} 

We independently vary the FP4 weight format (E3M0, E2M1, and E1M2), group size ($G\in{16,32,64,128}$), and scale format (FP32, FP16, E4M3, and E8M0). Fault resilience is measured relative to each format’s fault-free performance:
\[
R_{\mathrm{ppl}}(f)=\frac{\mathrm{PPL}(f)}{\mathrm{PPL}(0)},
\qquad
R_{\mathrm{acc}}(f)=\frac{\mathrm{Acc}(f)}{\mathrm{Acc}(0)},
\]
where $f$ is the fault fraction. Larger $R_{\mathrm{ppl}}$ and smaller $R_{\mathrm{acc}}$ indicate greater degradation. Relative perplexity is used for LLM characterization and relative accuracy for VLMs to separate fault-induced degradation from fault-free quantization quality. Absolute metrics are reported when evaluating model functionality. We evaluate Qwen3-0.6B~\cite{yang2025qwen3}, LLaMA-3.1-8B~\cite{grattafiori2024llama}, and Phi3-medium-4k~\cite{abdin2024phi3technicalreporthighly}, followed by validation on language, reasoning, and vision-language tasks. Complete details are in Appendix~\ref{app:fault_eval_setup}. Figure~\ref{fig:llama_fault_characterization} summarizes Qwen3-0.6B results: (a) FP4 weight formats, (b) group sizes, and (c)--(d) scale formats under weight and scale faults, respectively.

\begin{figure}[t] 
\centering
% Replace the four placeholders below with the final four-panel figure: % % 
\includegraphics[width=\linewidth] % 
{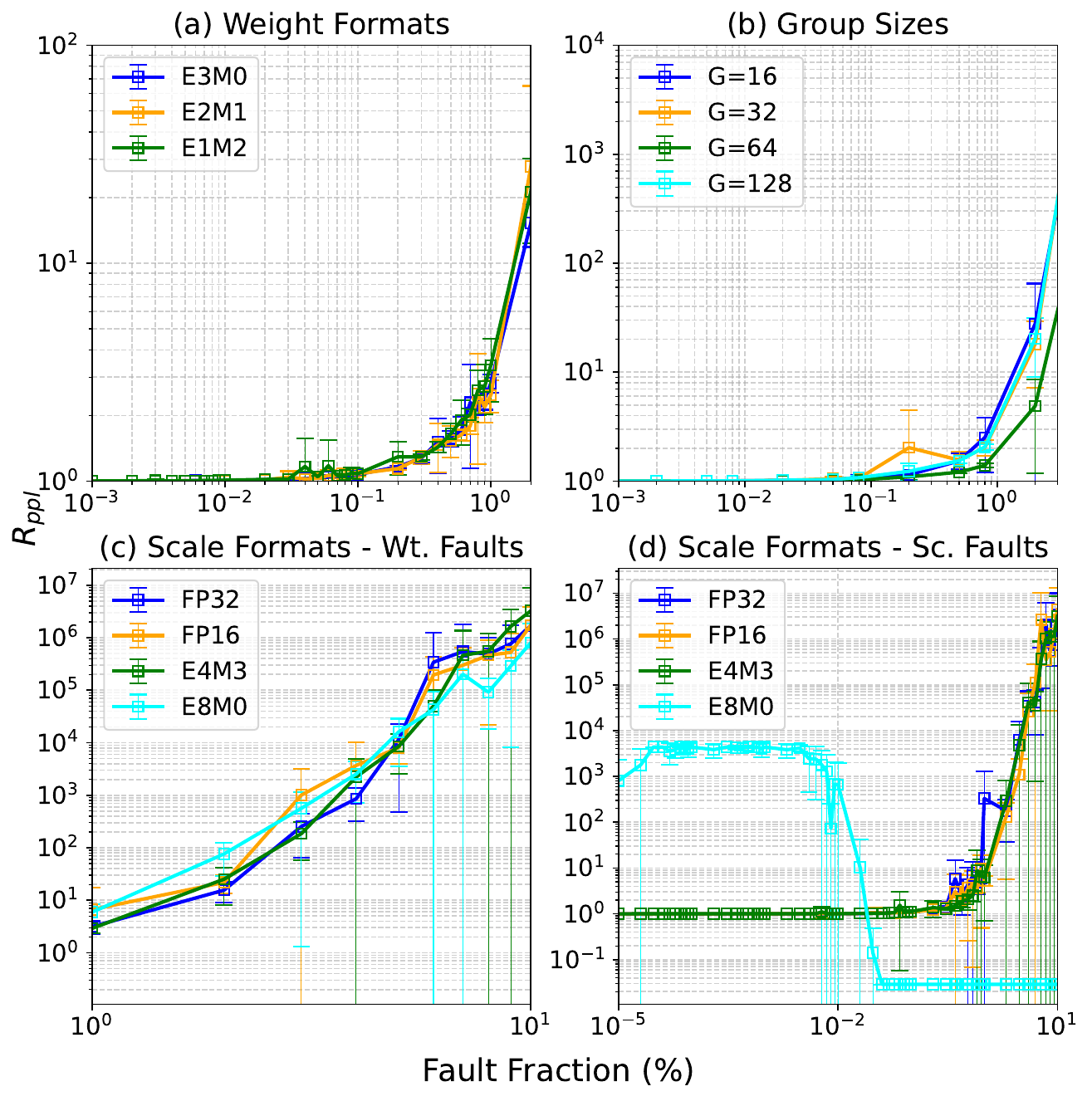} 
\caption{Effect of faults on FP4-quantized Qwen3-0.6B for varying weight formats, scale formats and group sizes.} 
\label{fig:llama_fault_characterization} \end{figure}

\subsection{Impact of Weight Representation} \label{subsec:fault_weight} 

To isolate weight-representation sensitivity to operand corruption in storage, interconnects, or PE buffers before MAC execution, we inject faults into E3M0-, E2M1-, and E1M2-quantized weights while fixing $G=16$. As shown in Figure~\ref{fig:llama_fault_characterization}(a), E2M1 yields the lowest $R_{ppl}$. For Qwen3-0.6B with FP32 scales at $f=2\times10^{-3}\%$, its $R_{ppl}$ is $1.01$, versus $1.25$ for E3M0 and $2.56$ for E1M2. E2M1 best balances dynamic range and precision. E3M0 is coarse, while E1M2 has insufficient range. \textbf{Thus, E2M1 is the most fault-resilient FP4 weight format.} Additional results are in Appendix~\ref{app:weight_representation}.

\subsection{Impact of Group Size} \label{subsec:fault_group} 

We now fix the weight format to E2M1 and study group-size sensitivity under faults in the quantized weights. Let $\widehat{w}*i(G)=s*{g_G(i)}q_i$ be reconstructed weight $i$, where $g_G(i)$ denotes its group, $s_{g_G(i)}$ the its scale, and $q_i$ its E2M1 weight. Since scales are computed before fault injection and remain unchanged, an MSB flip affects only the targeted weight. Under a first-order loss approximation, the impact is proportional to $2|\widehat{w}_i(G)\partial\mathcal{L}/\partial\widehat{w}_i|$, consistent with prior observations that parameter errors have highly non-uniform effects on model loss~\cite{rakin2019bitflip,dong2020hawqv2,lin2024awq}. Although group size does not change the number of directly corrupted weights, it changes the scales, quantized codes, and reconstructed-weight distribution because different blocks may have heterogeneous numerical distributions~\cite{jang2025blockdialect}. Consequently, it can alter per-weight fault sensitivity and trial-to-trial variability. As shown in Figure~\ref{fig:llama_fault_characterization}(b), the mean $R_{\mathrm{ppl}}$ is similar across group sizes, but the variability differs. For Qwen3-0.6B with FP32 scales at $f=0.2\%$, the standard deviations are $0.035$, $2.44$, $0.006$, and $0.01$ for $G=16$, $32$, $64$, and $128$, respectively. Thus, \textbf{$G=64$ yields the lowest observed variability} in these evaluations. Additional results are in Appendix~\ref{app:group_size}.

\subsection{Impact of Scale Representation} \label{subsec:fault_scales} 

Finally, we fix E2M1 weights and $G=64$ and compare FP32, FP16, E4M3, and E8M0 scales under weight and scale faults. Figures~\ref{fig:llama_fault_characterization}(c) and~\ref{fig:llama_fault_characterization}(d) show that FP16 yields the lowest or comparable $R_{\mathrm{ppl}}$, whereas E8M0 degrades most severely. At $f=0.5\%$ weight faults, FP16 achieves $R_{\mathrm{ppl}}=1.55$, compared with $2.02$, $1.57$, and $9.04$ for FP32, E4M3, and E8M0, respectively. Under weight faults, the scale format determines the stored scales, E2M1 codes, and dequantized weight distribution, thereby altering per-weight sensitivity. Scale faults due to corruption in scale memory, local scale registers, broadcast paths, or the scale-application unit, changes the value supplied to the PE datapath and affects every MAC operation in the corresponding group. The impact depends on the scale magnitude and group contents, not only the format range. \textbf{FP16 provides greater precision for outlier-driven groups and is less sensitive than FP32 in the evaluated configurations.} E8M0 is particularly vulnerable because all bits encode the exponent; an MSB fault therefore causes a large exponent adjustment during dequantization rather than a sign reversal. Consequently, $R_{\mathrm{ppl}}$ reaches $\mathcal{O}(10^{4})$ at $f=10^{-4}\%$ and becomes NaN/Inf for $f>10^{-3}\%$. Additional results are in Appendix~\ref{app:scale_representation}.

\section{Proposed \fram{} Quantization}
\label{sec:resfp4}

Section~\ref{sec:quant_decisions} identifies E2M1 as the most resilient evaluated weight format and FP16 as the least or comparably degrading scale format. Among the evaluated group sizes, $G=64$ shows the lowest variability, as discussed in Section~\ref{subsec:fault_group}. Unlike prior mixed-precision and outlier-aware methods focused primarily on quantization error, \textbf{\fram{}} jointly optimizes precision with fault-resilience. \textbf{\fram{}} uses E2M1 weights with FP16 scales and smaller groups for outlier rows, and E4M3 scales with larger groups elsewhere. This mixed-scale and group design improves fault resilience without the overhead of uniformly using FP16 scales~\cite{wangoptimizing}.

\begin{algorithm}[t]
\caption{\fram{} Quantization}
\label{alg:fp4_quant}
\begin{algorithmic}[1]
\Statex \textbf{Input:} Weight matrix $\mathbf{W} \in \mathbb{R}^{R \times C}$, z-score threshold $\tau$, non-outlier group size $g_{E4M3}$, outlier group size $g_{FP16}$.
\Statex \textbf{Output:} E2M1 weights $\hat{\mathbf{W}}$, scales $\mathbf{S}$, outlier mask $\mathbf{M}$.
\Statex\hrulefill

\Statex \textit{\% Identify outlier rows using matrix-level z-scores}
\State $\mu \leftarrow \textsc{Mean}(\mathbf{W})$,
       $\quad \sigma \leftarrow
       \textsc{PopulationStd}(\mathbf{W})$
\State $Z_{i,j}\leftarrow
       \dfrac{W_{i,j}-\mu}{\sigma+\varepsilon}$
       \Comment{Matrix-level normalization}
\State $M_i\leftarrow
       [\max_j|Z_{i,j}|>\tau]$
       \Comment{Row-level mask}

\Statex \textit{\% Quantize non-outlier rows}
\For{each row $i$ where $M_i = 0$}
    \State $\{\mathbf{G_k}\}$ = \texttt{PartitionGroups}($\mathbf{W}_{i,\cdot}$, $g_{E4M3}$)
    \For{each group  $\{\mathbf{G_k}\}$}
        \State $s_k \leftarrow$ \texttt{ComputeScale}($\mathbf{G_k}$, E4M3)
        \State $\mathbf{\hat{G}_k} \leftarrow \texttt{Quantize}_{\text{E2M1}}(\mathbf{G_k}, s_k)$
    \EndFor
    \State $\mathbf{\hat{W_{i, \cdot}}} \leftarrow \{\mathbf{\hat{G}_k}\}$ \Comment{Append to quantized weights}
    \State $\mathbf{S_{i, \cdot}} \leftarrow \{s_k\}$ \Comment{Append to scales tensor}
\EndFor

\Statex \textit{\% Quantize outlier rows (small group size, FP16 scales)}
\For{each row $i$ where $M_i = 1$}
    \State $\{\mathbf{G_k}\}$ = \texttt{PartitionGroups}($\mathbf{W}_{i,\cdot}$, $g_{FP16}$)
    \For{each group  $\{\mathbf{G_k}\}$}
        \State $s_k \leftarrow$ \texttt{ComputeScale}($\mathbf{G_k}$, FP16)
        \State $\mathbf{\hat{G}_k} \leftarrow \texttt{Quantize}_{\text{E2M1}}(\mathbf{G_k}, s_k)$ 
    \EndFor
    \State $\mathbf{\hat{W_{i, \cdot}}} \leftarrow \{\mathbf{\hat{G}_k}\}$ \Comment{Append to quantized weights}
    \State $\mathbf{S_{i, \cdot}} \leftarrow \{s_k\}$ \Comment{Append to scales tensor}
\EndFor

\State \Return $\hat{\mathbf{W}},\ \mathbf{S},\ \mathbf{M}$
\end{algorithmic}
\end{algorithm}

\subsection{Formalizing Mixed Quantization}
\label{subsec:quant_formulation}

We formalize \textbf{\fram{}} as outlier-aware quantization of $\mathbf{W}\in\mathbb{R}^{R\times C}$. Following prior z-score-based LLM quantization~\cite{li2026semq}, we compute the matrix-level mean $\mu$ and population standard deviation $\sigma$, and assign
\[
Z_{i,j}=\frac{W_{i,j}-\mu}{\sigma+\varepsilon},
\]
where, $\varepsilon$ ensures numerical stability. Row $i$ is marked as an outlier when $\max_j|Z_{i,j}|>\tau$, yielding the binary mask $\mathbf{M}$. Thus, normalization uses matrix-level statistics, while classification is performed row-wise. Non-outlier rows are partitioned into contiguous groups of size $g_{E4M3}$ and use E4M3 scales. Outlier rows use finer groups of size $g_{FP16}$ and FP16 scales. Grouped scaling and E2M1 weights produce the weight-code tensor $\hat{\mathbf{W}}$, scale tensors $\mathbf{S}$, and mask $\mathbf{M}$.

\subsection{Proposed Algorithm}
\label{subsec:resfp4_algo}

Algorithm~\ref{alg:fp4_quant} describes \textbf{\fram{}} quantization for a weight matrix $\mathbf{W}\in\mathbb{R}^{R\times C}$. The global mean $\mu$ and population standard deviation $\sigma$ of the matrix are computed. Each element is assigned a z-score $Z_{i,j}$, and row $i$ is marked as an outlier when $\max_j|Z_{i,j}|>\tau$. Thus, \textit{Lines~1--3} generate the binary row mask $\mathbf{M}$ using matrix-level z-scores and row-wise traversal. \textit{Lines~4--12} quantize non-outlier rows ($M_i=0$) in contiguous column-wise groups of size $g_{E4M3}$, while \textit{Lines~13--21} quantize outlier rows ($M_i=1$) using smaller groups. %If $C$ is not divisible by the group size, the final group is zero-padded and the padded codes are removed after quantization. 
For each group $\mathbf{G}_k$, the raw scale is
\[
s_k^{\mathrm{raw}} = \frac{\max_{w\in\mathbf{G}*k}|w|}{6},
\]
where, $6$ is the maximum magnitude of the E2M1 codebook described in Appendix~\ref{app:fp4_formats}. \texttt{ComputeScale} maps $s_k^{\mathrm{raw}}$ to the nearest representable E4M3 value for non-outlier groups and FP16 value for outlier groups. Each group is normalized using the decoded scale, and \texttt{Quantize}$_{\mathrm{E2M1}}$ maps each normalized weight to its nearest E2M1 value. Values $0$x$0$--$0$x$7$ represent non-negative values, while $0$x$8$--$0$x$F$ represent their negative counterparts. For all-zero groups, the stored scale and weight codes are zero. A decoded scale of one is used internally to prevent division by zero. The algorithm returns an E2M1 code tensor $\hat{\mathbf{W}}$, separate scale tensors for non-outlier and outlier rows, the mask $\mathbf{M}$, and metadata containing the group sizes, scale formats, weight format, and threshold. The two scale tensors collectively form $\mathbf{S}$ in Algorithm~\ref{alg:fp4_quant}. Since $\mathbf{M}$ is generated once during offline quantization and remains fixed during inference, we assume the metadata is protected using conventional protection mechanisms and restrict fault analysis to the larger weight and scale tensors. Metadata faults are left for future work.

\section{\fram{} Evaluation Results}\label{eval}

The LLMs in Section~\ref{subsec:fault_setup} are quantized using \textbf{\fram{}} with E2M1 weights. We set the z-score threshold to $\tau=6.0$, an extreme-tail criterion under a Gaussian assumption that identifies approximately $4.33\%$ of rows as outliers~\cite{dettmers2023qlora}. Non-outlier rows use $g_{E4M3}=64$, whereas outlier rows use $g_{FP16}=16$ (Section~\ref{subsec:fault_group}). %This configuration is validated by the ablation study in Section~\ref{subsec:ablation}.

\subsection{Fault Resilience Evaluation}
We compare \textbf{\fram{}} against an E4M3-scaled E2M1 FP4 baseline. E4M3 is selected since it is the block-scale format used by NVFP4, a hardware-native FP4 representation supported by recent NVIDIA GPU architectures, including Blackwell and Rubin.~\cite{alvarez2025nvfp4}. We set $G=64$ based on the group-size characterization in Section~\ref{subsec:fault_group}.
% The fault resilience of \textbf{\fram{}} is assessed by comparing it against an FP4 model with E4M3 scales and E2M1 weights defined in Section~\ref{sec:background} across all rows with $G=64$. 

\subsubsection{\textbf{Weight Faults:}}
Bit-flip faults are injected into the quantized weights of the models under investigation. Model perplexity is measured for each fault fraction $f\in [10^{-5}, 10^{1}]\%$.

\begin{table}[t]
\centering
\caption{\small $R_{ppl}$ of LLMs under weight faults. Comparison of \fram{} and conventional E4M3-scaled FP4 across different fault fractions.}
\label{tab:resfp4_weights_llm}

\begingroup
\setlength{\tabcolsep}{1mm}

\begin{tabular}{llccc}
\toprule
\textbf{\small Model} & \textbf{\small Format}
& \multicolumn{3}{c}{\textbf{\small Fault Fraction, $f$}} \\
\cmidrule(lr){3-5}
&
% & \textbf{0.05$\%$}
& \textbf{\small 0.1$\%$}
% & \textbf{\small 0.5$\%$}
& \textbf{\small 1.0$\%$}
& \textbf{\small 3.0$\%$} \\
\midrule

\multirow{2}{*}{\small Qwen3-0.6B}
& \small E4M3
% & $1 \pm 0.01$
& \small $1.03 \pm 0.07$
% & \small $2.12 \pm 0.34$
& \small $3.41 \pm 2.51$
& \small $\mathcal{O}(10^{3})$ \\

& \small \fram{}
% & $1 \pm 0.01$
& \small $1.02 \pm 0.02$
% & \small $2.05 \pm 0.07$
& \small $2.56 \pm 1.06$
& \small $\mathcal{O}(10^{3})$ \\

\midrule

\multirow{2}{*}{\small LLaMA-3.1}
& E4M3
% & $1 \pm 0.00$
& \small $1.02 \pm 0.01$
% & \small $1.37 \pm 0.04$
& \small $3.39 \pm 0.15$
& \small $15.98 \pm 1.07$ \\

& \small \fram{}
% & $1 \pm 0.00$
& \small $1.01 \pm 0.00$
% & \small $1.37 \pm 0.01$
& \small $2.43 \pm 0.06$
& \small $4.64 \pm 0.56$ \\

\midrule

\multirow{2}{*}{\small Phi3-medium}
& \small E4M3
% & $1 \pm 0.00$
& \small $1.49 \pm 0.00$
% & \small $1.49 \pm 0.08$
& \small $1.59 \pm 0.07$
& \small $13.60 \pm 0.74$ \\

& \small \fram{}
% & $1 \pm 0.00$
& \small $1.04 \pm 0.00$
% & \small $1.24 \pm 0.08$
& \small $1.57 \pm 0.06$
& \small $8.36 \pm 0.42$ \\

\bottomrule
\end{tabular}

\endgroup
\end{table}

\textbf{LLMs:} Table~\ref{tab:resfp4_weights_llm} reports $R_{\mathrm{ppl}}$ across fault fractions for Qwen3-0.6B, LLaMA-3.1-8B, and Phi3-medium-4k. \textbf{\fram{}} remains close to the E4M3 baseline up to $f\approx10^{-1}\%$, after which $R_{\mathrm{ppl}}$ rises sharply but consistently more slowly than with uniform E4M3 scales. For Qwen3-0.6B at $f=1\%$, $R_{\mathrm{ppl}}$ decreases from $3.41$ to $2.56$, a $1.33\times$ improvement. For LLaMA-3.1-8B at $f=3\%$, it decreases from $15.98$ to $4.64$. This improvement stems from the outlier-aware \textbf{\fram{}}. With $g_{FP16} < g_{E4M3}$, each fault impacts a smaller subset of weights, limiting its effect in the model.

\begin{figure}[t]
    \centering
    \includegraphics[width=0.95\linewidth]{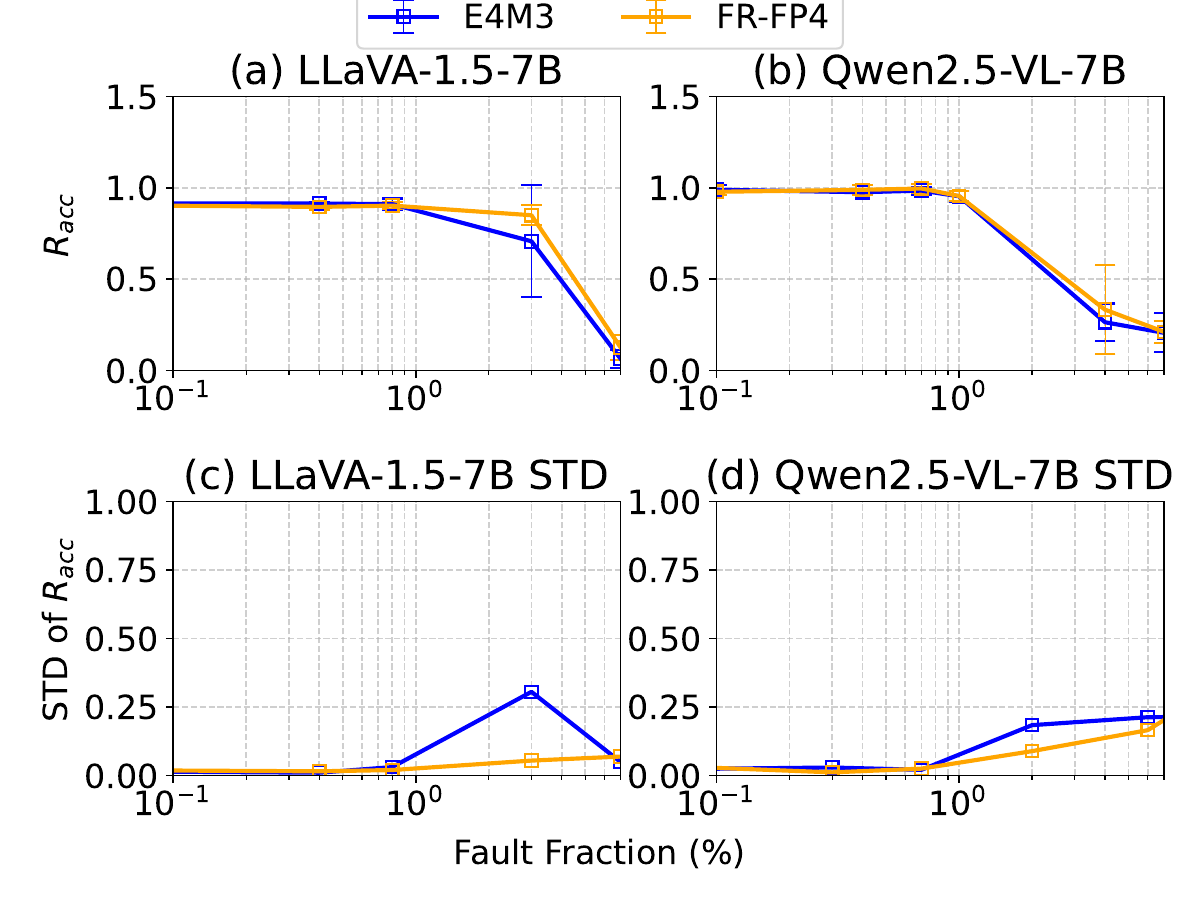}
    \caption{\fram{} for VLMs under faults in weights.}
    \label{fig:resfp4_weights_vlm}
\end{figure}

\textbf{VLMs:} Figure~\ref{fig:resfp4_weights_vlm} shows the resulting $R_{acc}$ on the VQAv2 dataset and their standard deviations across fault fractions for LLaVA-1.5-7B and Qwen2.5-VL-7B. For fault fraction $f<1\%$, both methods maintain $R_{acc}$ near their fault-free performance of $1.00$. %benchmark reported in Table~\ref{tab:baseline_results_vlm}. 
At $f=5\%$, LLaVA-1.5-7B quantized using only E4M3 scales achieves a mean $R_{acc}$ of $0.69$ with a standard deviation of $0.28$. In contrast, \textbf{\fram{}} improves the mean $R_{acc}$ to $0.85$ (a $23.2\%$ relative improvement) while reducing the standard deviation from $0.28$ to $0.04$, indicating substantially more robust performance under faults.

% At $f=5\%$, the mean model accuracy for LLaVA-1.5-7B quantized using \textbf{\fram{}} is at $65\%$ with a standard deviation of $3\%$. On the contrary, when this model is quantized using only E4M3 scales, the mean model accuracy drops to $52\%$ with a standard deviation of $21.33\%$. This confirms that \textbf{\fram{}} improves the resilience of VLMs by X\%.

\subsubsection{\textbf{Scale Faults:}}
We next consider faults in the scale values, with fault fractions, $f \in [10^{-5}, 10^{1}]\%$. %These values cover both realistic and stress-test conditions of fault occurrence.

\begin{table}[b]
\centering
\caption{\small $R_{ppl}$ of LLMs under scale faults. Comparison of \fram{} and conventional E4M3-scaled FP4 across different fault fractions.}
\label{tab:resfp4_scales_llm}
% \renewcommand{\arraystretch}{1.2}
% \resizebox{\linewidth}{!}{%
\begingroup
\setlength{\tabcolsep}{1mm}

\begin{tabular}{llccccc}
\toprule
\textbf{\small Model} & \textbf{\small Format}
& \multicolumn{3}{c}{\textbf{\small Fault Fraction, $f$}} \\
\cmidrule(lr){3-5}
&
% & \textbf{0.05$\%$}
& \textbf{0.1$\%$}
& \textbf{0.8$\%$}
% & \textbf{1.0$\%$}
& \textbf{3.0$\%$} \\
\midrule

\multirow{2}{*}{\small Qwen3-0.6B}
& \small E4M3
% & $1 \pm 0.05$
& \small $1.03 \pm 0.02$
& \small $3.41 \pm 1.45$
% & $9.92 \pm 8.70$
& \small $\mathcal{O}(10^{4})$ \\

& \small \fram{}
% & $1 \pm 0.03$
& \small $1.02 \pm 0.02$
& \small $2.24 \pm 0.18$
% & $8.53 \pm 1.76$
& \small $\mathcal{O}(10^{4})$ \\

\midrule

\multirow{2}{*}{\small LLaMA-3.1}
& \small E4M3
% & $1 \pm 0.00$
& \small $1.02 \pm 0.01$
& \small $3.19 \pm 0.02$
% & $3.43 \pm 1.66$
& \small $8.01 \pm 30.22$ \\

& \small \fram{}
% & $1 \pm 0.00$
& \small $1.01 \pm 0.00$
& \small $2.71 \pm 0.01$
% & $3.26 \pm 0.04$
& \small $5.75 \pm 1.77$ \\

\midrule

\multirow{2}{*}{\small Phi3-medium}
& \small E4M3
% & $1 \pm 0.00$
& \small $1.01 \pm 0.01$
& \small $5.24 \pm 0.06$
% & $6.54 \pm 0.07$
& \small $12.39 \pm 0.46$ \\

& \small \fram{}
% & $1 \pm 0.00$
& \small $1.01 \pm 0.01$
& \small $4.24 \pm 0.06$
% & $5.56 \pm 0.04$
& \small $7.81 \pm 0.19$ \\

\bottomrule
\end{tabular}%
\endgroup

\end{table}

% \begin{figure}[t]
%     \centering
%     \includegraphics[width=0.8\linewidth]{Figures/vlm_resfp4_weight_faults_v4.pdf}
%     \caption{\fram{} for VLMs under faults in weights.}
%     \label{fig:resfp4_weights_vlm}
% \end{figure}

% \begin{figure}[b]
%     \centering
%     \includegraphics[width=0.8\linewidth]{Figures/vlm_resfp4_scale_faults_v5.pdf}
%     \caption{\fram{} performance under faults in scales (VLMs).}
%     \label{fig:resfp4_scales_vlm}
% \end{figure}

\textbf{{LLMs:}} Table~\ref{tab:resfp4_scales_llm} shows $R_{ppl}$ across fault fractions for Qwen3-0.6B, LLaMA-3.1-8B and Phi3-medium-4k. Both methods remain stable for $f < 10^{-1}\%$, after which $R_{ppl}$ increases rapidly. At fault fraction $f=0.8\%$, Qwen3-0.6B reaches $R_{ppl} = 3.41$ under E4M3, compared to $R_{ppl}=2.24$ under \textbf{\fram{}}. For LLaMA-3.1-8B at $f = 3\%$, $R_{ppl}$ reduces from $8.01$ to $5.75$. This is due to smaller group sizes in outlier rows that limit the weights affected by a faulty scale.

% \textbf{{LLMs:}} Table~\ref{tab:resfp4_scales_llm} shows perplexity across fault rates for Qwen3-0.6B, LLaMA-3.1-8B and Phi3-medium-4k. Both methods remain stable for $f < 10^{-1}\%$, after which perplexity increases rapidly. At fault fraction $f=0.8\%$, Qwen3-0.6B reaches $120.5$ perplexity under E4M3, compared to $65.5$ under \textbf{\fram{}}. For LLaMA-3.1-8B at $f = 1\%$, perplexity reduces from $40$ to $23.5$. This improvement results from smaller group sizes in outlier rows, which limit the weights affected by a faulty scale.

\begin{figure}[b]
    \centering
    \includegraphics[width=0.95\linewidth]{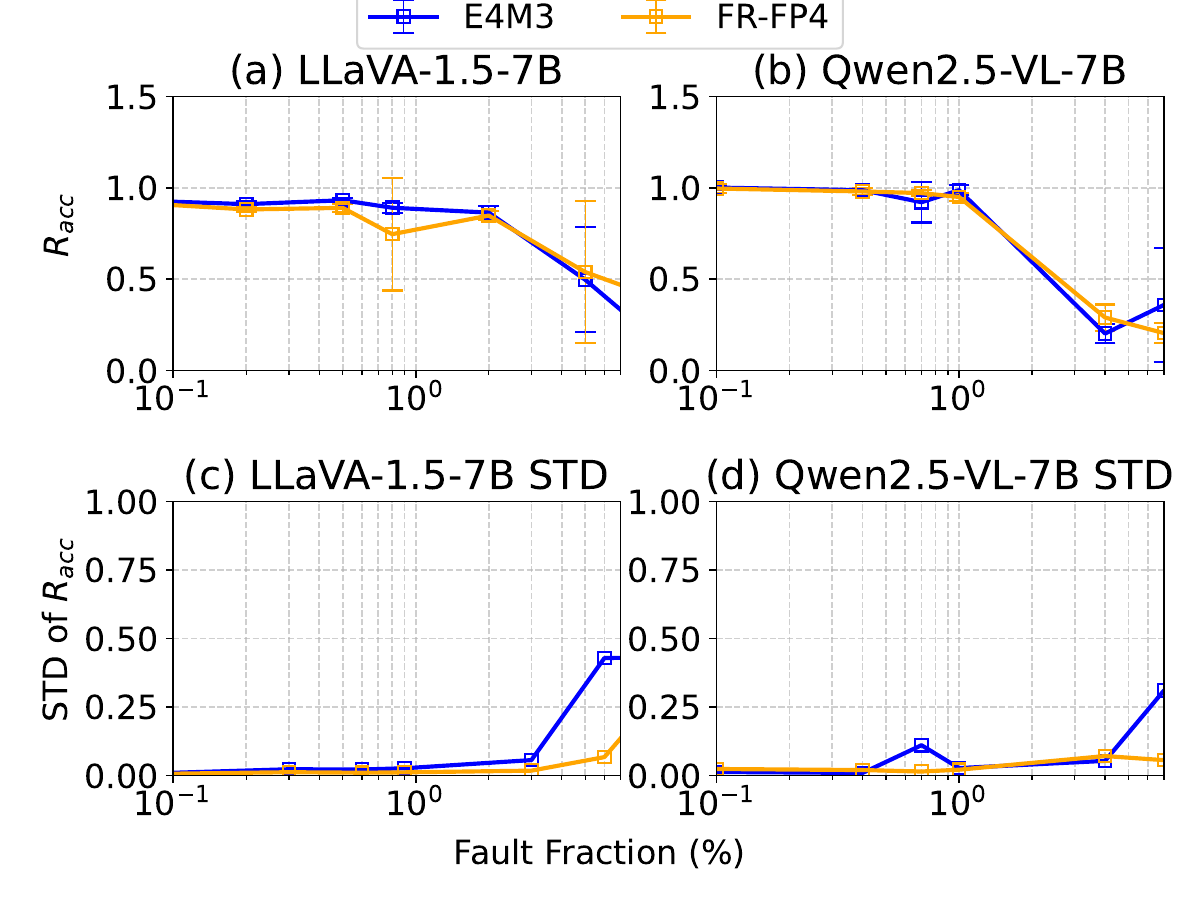}
    \caption{\fram{} performance under faults in scales (VLMs).}
    \label{fig:resfp4_scales_vlm}
\end{figure}

\textbf{{VLMs:}} Figure~\ref{fig:resfp4_scales_vlm} shows $R_{acc}$ and standard deviation for LLaVA-1.5-7B and Qwen2.5-VL-7B on VQAv2. Both models remain stable for fault fraction $f < 1\%$. Beyond this, accuracy degrades sharply under E4M3, while \textbf{\fram{}} degrades more gradually. At $f=6\%$, LLaVA-1.5-7B achieves $0.55$ $R_{acc}$ under \textbf{\fram{}} compared to $0.49$ under quantization using only E4M3 scales. Additionally, standard deviation reduces from $0.46$ to $0.09$, indicating improved stability.

\subsubsection{\textbf{Accuracy Without Faults:}} \label{subsubsec:fault_free_accuracy} In addition to improving fault resilience, \textbf{\fram{}} generally provides higher fault-free accuracy and lower perplexity than conventional FP4 quantization using E4M3 scales. Across the evaluated LLMs and VLMs, \textbf{\fram{}} remains competitive with BF16 while recovering a substantial portion of the accuracy lost under uniform low-precision scaling. For example, on Qwen3-0.6B, \textbf{\fram{}} reduces WikiText perplexity from $35.30$ to $29.26$ and improves ARC-E accuracy from $52.36\%$ to $74.33\%$ compared with E4M3 scaling. This improvement arises because the selective use of FP16 scales preserve the range and precision required by outlier-containing groups, reducing quantization error for the weights sharing those scales. Detailed results for all LLM and VLM benchmarks are provided in Appendix~\ref{app:fault_free_accuracy}.

\subsubsection{\textbf{Comparison with MXFP4 and NVFP4:}}

\begin{figure}[t]
    \centering
    \includegraphics[width=0.95\linewidth]{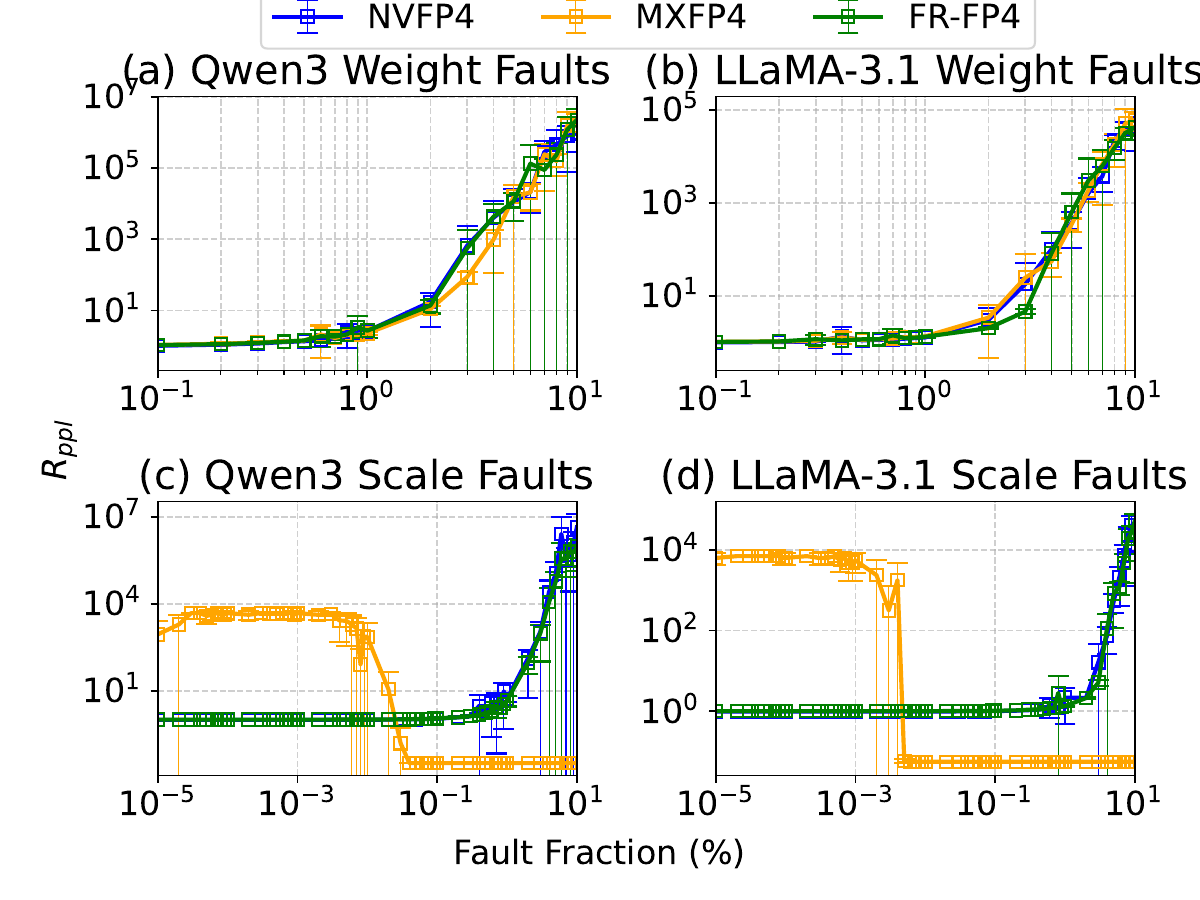}
    \caption{\fram{} performance over MXFP4/NVFP4.}
    \label{fig:resfp4_comparison}
\end{figure}

We compare \textbf{\fram{}} with MXFP4~\cite{rouhani2023microscaling} and NVFP4~\cite{nvfp4} under weight and scale faults. NVFP4 uses E2M1 weights, E4M3 group scales, $G=16$, a global FP32 scale, and 1D scaling. Figure~\ref{fig:resfp4_comparison} reports WikiText $R_{\mathrm{ppl}}$ for Qwen3-0.6B and LLaMA-3.1-8B. For LLaMA-3.1-8B with $3\%$ faulty weights, \textbf{\fram{}} achieves $R_{\mathrm{ppl}}=4.64$, compared with $18.41$ for NVFP4 and $24.68$ for MXFP4. With faults in $2\%$ of the group scales, $R_{\mathrm{ppl}}$ is $2.11$ for \textbf{\fram{}} and $2.18$ for NVFP4. MXFP4 reaches $R_{\mathrm{ppl}}=\mathcal{O}(10^{4})$ even for $f<10^{-3}\%$ scale faults and produces NaN/Inf values for $f>10^{-3}\%$, as discussed in Section~\ref{subsec:fault_scales}. Overall, \textbf{\fram{}} is the most resilient, followed by NVFP4 and MXFP4.

% We next compare \textbf{\fram{}} against MXFP4~\cite{rouhani2023microscaling} and NVFP4~\cite{nvfp4} in terms of fault resilience. For the assessments on NVFP4, the quantization has been performed with E2M1 weights, E4M3 scales, $G=16$, and a global FP32 scale. The weights use 1D NVFP4 scaling. The faults are injected in weights and group-wise scales. Figure~\ref{fig:resfp4_comparison} reports model $R_{ppl}$ on WikiText under faults injected into weights and scales for Qwen3-0.6B and LLaMA-3.1-8B. When $f = 3\%$ of weights are faulty, LLaMA-3.1-8B has an $R_{ppl}$ of $4.64$ with \textbf{\fram{}}, compared to $18.41$ and $24.68$ with NVFP4 and MXFP4, respectively. For faults affecting $f = 2\%$ of the scales, the $R_{ppl}$ is $2.11$ for \textbf{\fram{}} and $2.18$ for NVFP4. For MXFP4, even at $f < 10^{-3}\%$, $R_{ppl}$ is $\mathcal{O}(10^{4})$, and for $f > 10^{-3}\%$, inference results in NaN/Inf values, as discussed in Section~\ref{subsec:fault_scales}. Overall, \textbf{\fram{}} shows the most resilience, followed by NVFP4 and MXFP4.

\subsection{\blue{Performance of \fram{} LLMs under Faults}} 
\label{subsec:resfp4_application_faults} 

\begin{figure}[t] 
\centering 
\includegraphics[width=0.95\linewidth]{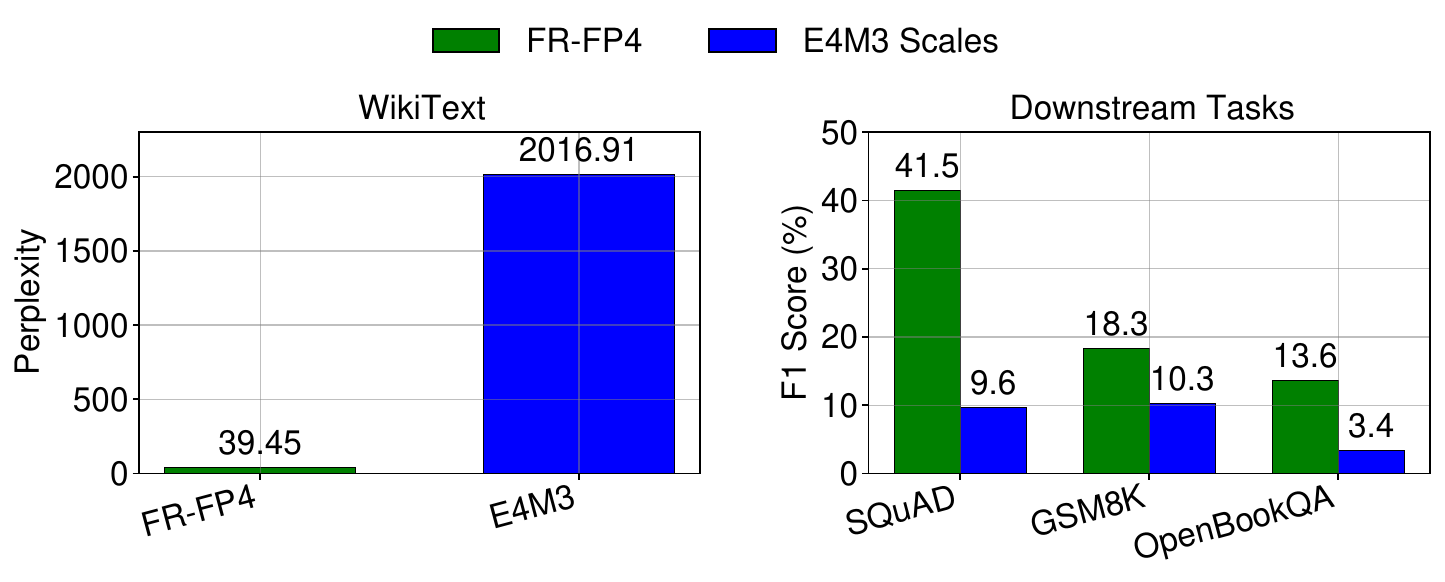} 
\caption{Performance of LLaMA-3.1-8B at $f=2\%$ in terms of perplexity and token-overlap F1 scores.}
\label{fig:realistic} 
\end{figure} 

\blue{To evaluate functionality under severe faults, we inject faults into $2\%$ of LLaMA-3.1-8B’s quantized weights, corresponding to approximately $1.6\times10^{8}$ faulty weights. As shown in Figure~\ref{fig:realistic}, \textbf{\fram{}} outperforms uniform E4M3 scaling, reducing WikiText perplexity from $2016.91$ to $39.45$ and increasing SQuAD F1 from $9.63\%$ to $41.45\%$. Downstream scores are averaged over the same ten fault realizations used for WikiText. This improvement stems from using FP16 scales and finer groups for outlier rows while retaining E4M3 scales elsewhere. Although each fault affects one weight, the scale format and group size determine the E2M1 codes and reconstructed magnitudes exposed to faults. By accurately representing outlier-driven scales and limiting their quantization influence, \textbf{\fram{}} yields a less fault-sensitive representation and preserves functionality when a naive FP4 quantization becomes unusable. Complete results are in Appendix~\ref{app:faulted_application_performance}.}

\subsection{Ablation Studies}
\label{subsec:ablation}

\begin{figure}[t]
\centering
\includegraphics[width=1.0\linewidth]{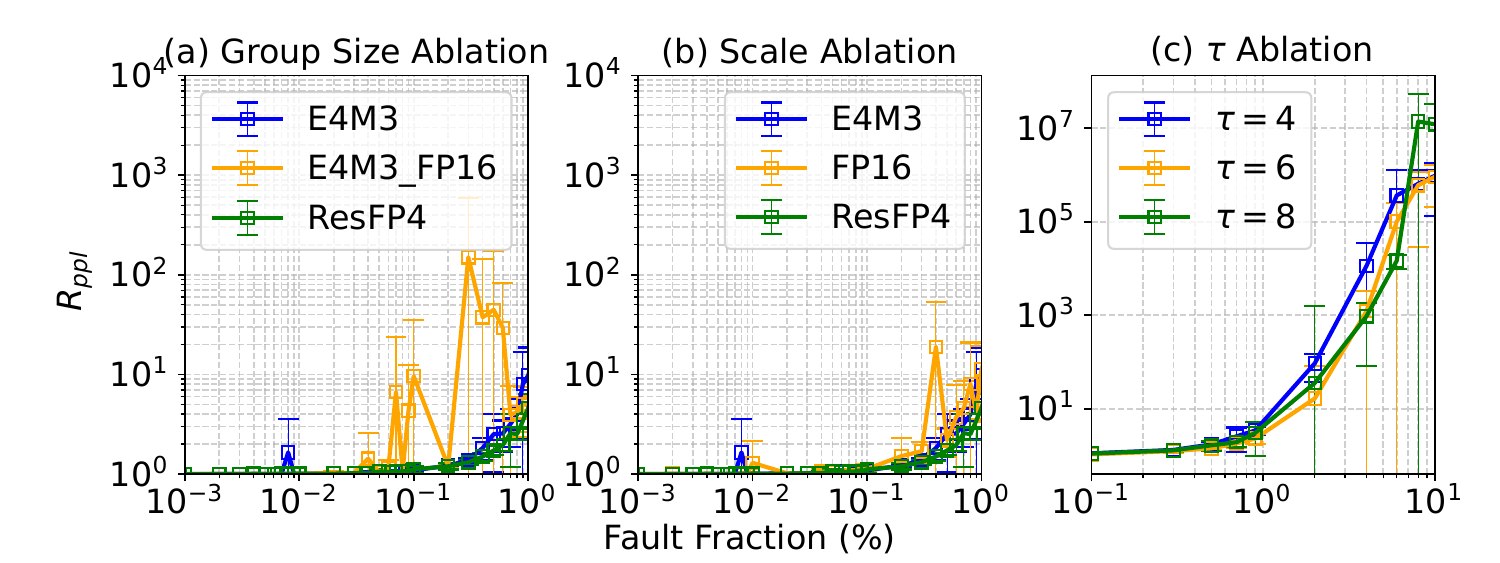}
\caption{\fram{} ablation study.}
\label{fig:resfp4_ablation}
\end{figure}

Mixed quantization in \textbf{\fram{}} combines three choices: finer grouping for outlier rows, selective FP16 scales, and a z-score threshold of $\tau=6$. Figure~\ref{fig:resfp4_ablation} evaluates their individual contributions on Qwen3-0.6B under weight faults.

Figure~\ref{fig:resfp4_ablation}(a) compares uniform E4M3 scaling with $G=64$, mixed E4M3/FP16 scaling with $G=64$ for all rows, and \textbf{\fram{}} with $g_{E4M3}=64$ and $g_{FP16}=16$. Their baseline perplexities are $34.64$, $31.98$, and $29.26$, respectively. Each configuration is normalized by its own fault-free perplexity, and identical fault locations are used across configurations. At $f=0.3\%$, fixed-$G$ mixed scaling reaches $R_{\mathrm{ppl}}=149.97$, whereas \textbf{\fram{}} achieves $1.31$. Thus, the improvement is not explained solely by fault-free quality; finer outlier grouping also changes the scales, E2M1 codes, and reconstructed weight magnitudes, making the representation empirically less sensitive to the same faults. Figure~\ref{fig:resfp4_ablation}(b) compares uniform E4M3, uniform FP16, and \textbf{\fram{}}, all using $G=64$ except for \textbf{\fram{}} outlier rows. Their fault-free perplexities are $34.64$, $31.90$, and $29.26$. At $f=0.4\%$, uniform FP16 scaling gives a mean $R_{\mathrm{ppl}}$ of $18.94$, compared with $1.5$ for \textbf{\fram{}} under paired fault locations. Therefore, uniformly increasing scale precision is insufficient; resilience requires both selective FP16 scaling and finer grouping for outlier rows. Figure~\ref{fig:resfp4_ablation}(c) evaluates $\tau\in{4.0,6.0,8.0}$ using paired fault locations. Their baseline perplexities are $30.04$, $29.26$, and $30.53$, respectively. At $\tau=4.0$, the outlier fractions are $33.33\%$, $44.26\%$, and $39.69\%$ for Qwen3-0.6B, LLaMA-3.1-8B, and Phi3-medium-4k. For Qwen3-0.6B, $\tau=6.0$ provides the lowest $R_{\mathrm{ppl}}$, particularly for $f>10^{-1}\%$. At $f=2\%$, its mean $R_{\mathrm{ppl}}$ is $16.64$, versus $94.01$ for $\tau=4.0$ and $34.85$ for $\tau=8.0$. With only $4.33\%$ outlier rows, compared with $1.43\%$ for $\tau=8.0$, $\tau=6.0$ offers the best evaluated trade-off among fault resilience and storage overhead.

\subsection{Overhead Compared with ECC} \label{subsec:ecc_overhead}

\blue{
We compare \textbf{\fram{}} with weight-level ECC and word-level SECDED in terms of storage overhead and fault resilience. Overhead is measured relative to conventional FP4 using E2M1 weights and one 8-bit E4M3 scale per $G=64$ weights. For \textbf{\fram{}}, it accounts for mixed E4M3/FP16 scales, finer outlier grouping, and the row-wise mask; for ECC, it includes parity bits, while SERA-Float preserves the original scale bit width without additional storage. Across the evaluated LLMs and VLMs, \textbf{\fram{}} incurs only $0.710\%$--$1.176\%$ overhead, compared with $72.72\%$ for independently Hamming-protected FP4 weights. Word-level SECDED reduces this to $12.12\%$--$96.96\%$, depending on the dataword size, normalized by FP4 weights and amortized scale storage. At a $1\%$ weight-fault fraction on Qwen3-0.6B, \textbf{\fram{}} achieves $R_{\mathrm{ppl}}=2.25$, compared with $3.81$ for 32-bit-word SECDED, whose correction coverage falls to $67.18\%$ as multi-bit codeword errors increase. Under our evaluation policy, uncorrectable words are used unchanged. Unlike SECDED, which relies on parity-based detection and correction, \textbf{\fram{}} mitigates fault propagation through outlier-aware grouping and heterogeneous scale precision, achieving higher resilience with substantially lower overhead and no ECC computations. More details are in Appendix~\ref{app:ecc_comparison}.}

\section{Conclusion}
\label{sec:conclusion}
In this work, we address a critical gap in understanding the fault resilience of FP4-quantized LLMs through a systematic study of weight formats, group sizes, and scaling representations. Our analysis identifies E2M1 weights, and FP16 scaling factors as the most resilient configuration, with group size of $G=64$ observed to show the least variability. Based on these findings, we propose \textbf{\fram{}}, a fault-informed FP4 quantization scheme that combines outlier-aware grouping with adaptive scale precision to balance model accuracy and reliability. Ablation studies show that improved resilience requires the joint use of smaller group sizes and FP16 scales for outlier rows. Across multiple LLMs, \textbf{\fram{}} achieves up to $3.44\times$ and $1.39\times$ lower mean $R_{ppl}$ under weight and scale faults, respectively, enabling more reliable deployment of FP4-quantized models across diverse hardware platforms.

\bibliography{aaai2027}
\clearpage
\appendix

\section{Additional Background on FP4 Quantization Formats} 
\label{app:fp4_formats} 

\subsection{FP4 Weight Formats} 
\label{app:weight_formats} 

The weight format defines the 4-bit floating-point representation used for each quantized weight. Common FP4 formats include E3M0, E2M1, and E1M2~\cite{lee2025mx+}. The number following E denotes the number of exponent bits, while the number following M denotes the number of mantissa bits. The remaining bit represents the sign. These formats provide different trade-offs between dynamic range and precision. Under the exponent biases and subnormal-value convention used in our implementation, the non-negative magnitude codebooks are $\mathcal{Q}^{+}_{\mathrm{E3M0}}=\{0,0.25,0.5,1,2,4,8,16\}$, $\mathcal{Q}^{+}_{\mathrm{E2M1}}=\{0,0.5,1,1.5,2,3,4,6\}$, and $\mathcal{Q}^{+}_{\mathrm{E1M2}}=\{0,0.5,1,1.5,2,2.5,3,3.5\}$. The complete codebook for each format contains these magnitudes and their negative counterparts, with the sign bit selecting the corresponding sign. E3M0 assigns all three non-sign bits to the exponent, providing the largest dynamic range, approximately $-16.0$ to $16.0$, but no explicit mantissa precision. E2M1 provides a moderate range, approximately $-6.0$ to $6.0$, with one mantissa bit. E1M2 provides finer precision through two mantissa bits but has a smaller range, approximately $-3.5$ to $3.5$.

% The weight format defines the 4-bit floating-point representation used for each quantized weight. Common FP4 formats include E3M0, E2M1, and E1M2~\cite{lee2025mx+}. The number following E denotes the number of exponent bits, while the number following M denotes the number of mantissa bits. The remaining bit represents the sign. These formats provide different trade-offs between dynamic range and precision. E3M0 assigns all three non-sign bits to the exponent, providing the largest dynamic range, approximately $-16.0$ to $16.0$, but no explicit mantissa precision. E2M1 provides a moderate range, approximately $-6.0$ to $6.0$, with one mantissa bit. E1M2 provides finer precision through two mantissa bits but has a smaller range, approximately $-3.5$ to $3.5$. 

\subsection{Scale Formats} 
\label{app:scale_formats} 

\begin{figure}[t] 
\centering 
\includegraphics[width=0.85\linewidth] {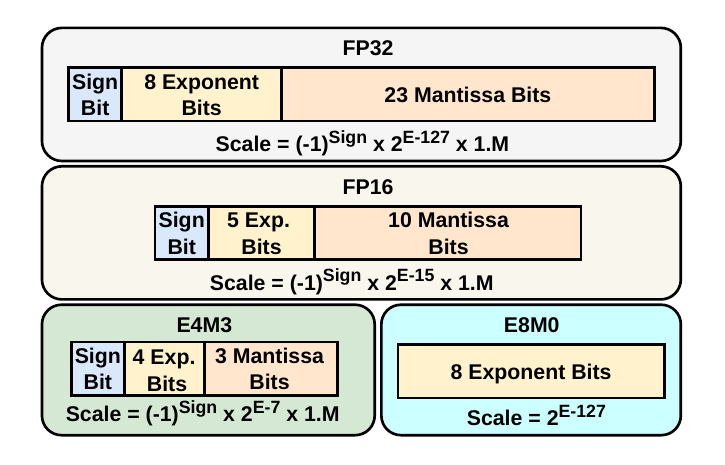} 
\caption{Scale formats commonly used with FP4 weights.} 
\label{fig:scale_formats} 
\end{figure}

Scale formats determine the precision and dynamic range of the group-wise scaling factors. Because each scale must represent the range of multiple FP4 weights, scales are typically stored using a higher-precision format. FP32 and FP16 are standard floating-point formats containing sign, exponent, and mantissa fields~\cite{kahan1996ieee}. E4M3 is a compact 8-bit floating-point format containing one sign bit, four exponent bits, and three mantissa bits~\cite{lee2025mx+}. E8M0 allocates all eight bits to the exponent and therefore represents only power-of-two scaling factors~\cite{rouhani2023microscaling}. This provides a wide dynamic range and enables efficient hardware implementation, but offers coarser scaling granularity than formats containing mantissa bits. Figure~\ref{fig:scale_formats} illustrates the scale formats considered in this work.

\subsection{Representative FP4 Quantization Schemes} 
\label{app:representative_fp4} 

Several FP4 quantization schemes have been proposed with different trade-offs between representational flexibility, storage overhead, and hardware efficiency. Table~\ref{tab:fp4_formats} compares NVFP4, MXFP4, and BitsAndBytes FP4 in terms of their weight format, scale format, group size, and use of double quantization. NVFP4 uses E2M1 weights with E4M3 scaling factors and a fixed group size of $G=16$ to improve quantization fidelity~\cite{nvfp4}. MXFP4 also uses E2M1 weights but adopts E8M0 power-of-two scales and a group size of $G=32$, simplifying scaling operations in hardware~\cite{rouhani2023microscaling}. BitsAndBytes FP4 uses FP32 scales and supports configurable group sizes and optional double quantization, providing greater flexibility for LLM inference pipelines~\cite{dettmers2022gpt3}.

\begin{table}[b] 
\caption{Comparison of representative FP4 quantization schemes.} 
\label{tab:fp4_formats} 
\centering 
\small 
\begin{tabular}{ccccc} 
\hline 
\textbf{Scheme} & \textbf{Weights} & \textbf{Scales} & \textbf{Group Size} & \textbf{Double Quant.} \\ 
\hline NVFP4 & E2M1 & E4M3 & 16 & \checkmark \\ 
MXFP4 & E2M1 & E8M0 & 32 & $\times$ \\ 
BnB & E2M1 & FP32 & Config. & Configurable \\ 
\hline 
\end{tabular} 
\end{table}

\section{Detailed FP4 Fault Characterization}
\label{app:fault_characterization}

\subsection{Evaluation Setup}
\label{app:fault_eval_setup}

We systematically evaluate the effects of three FP4 quantization
parameters: (i) the weight format, selected from E3M0, E2M1, and E1M2; (ii) the group size, selected from $G\in\{16,32,64,128\}$; and (iii) the scale format, selected from FP32, FP16, E4M3, and E8M0. Each parameter is varied independently to isolate its effect on fault resilience.

For fault characterization, we normalize model performance by the corresponding fault-free configuration using
\[
R_{\mathrm{ppl}}(f)
=
\frac{\mathrm{PPL}(f)}{\mathrm{PPL}(0)},
\qquad
R_{\mathrm{acc}}(f)
=
\frac{\mathrm{Acc}(f)}{\mathrm{Acc}(0)},
\]
where $\mathrm{PPL}(f)$ and $\mathrm{Acc}(f)$ denote perplexity and accuracy under fault fraction $f$, while $\mathrm{PPL}(0)$ and $\mathrm{Acc}(0)$ denote their fault-free values. A larger $R_{\mathrm{ppl}}$ or a smaller $R_{\mathrm{acc}}$ indicates greater fault-induced degradation. Absolute perplexity and accuracy are reported when assessing the resulting model performance and retained application-level functionality.

We evaluate Qwen3-0.6B~\cite{yang2025qwen3}, LLaMA-3.1-8B~\cite{grattafiori2024llama}, and Phi3-medium-4k~\cite{abdin2024phi3technicalreporthighly}. For each model, we apply FP4 quantization to the weight tensors of the linear projections in the attention blocks and MLP modules. This includes the query, key, value, and attention-output projections, together with the corresponding MLP projection layers. This module-level scope is consistent with common BitsAndBytes-style quantization, which applies low-precision representations through quantized linear layers~\cite{dettmers2022gpt3,dettmers2023qlora}. Parameter classes outside these attention and MLP linear projections are not included in the evaluated quantization procedure.

Each faulty model is evaluated using 150 samples uniformly drawn from the WikiText-2-raw-v1 validation split~\cite{merity2018scalable}. Each sample has a sequence length of 128 tokens, and perplexity is computed over all evaluated tokens. We additionally evaluate the selected configuration on MMLU~\cite{mmlu}, ARC-Easy~\cite{arceasy}, ARC-Challenge~\cite{arcchallenge}, OpenBookQA~\cite{openbookqa}, and PIQA~\cite{piqa}.

To assess generalization across modalities, we evaluate LLaVA-1.5-7B~\cite{liu2023llava} and Qwen2.5-VL-7B~\cite{qwen2_5vl} on VQAv2~\cite{Goyal_2017_CVPR} and TextVQA~\cite{singh2019towards}. For the VLMs, the same quantization procedure is applied to the attention and MLP linear projections of the quantized language-model component and the vision multimodal projector. Relative accuracy is used for VLM fault-characterization experiments, while absolute task metrics are reported when assessing retained task-level performance. All experiments are conducted on NVIDIA A100 GPUs using Python 3.9.

% We systematically evaluate the effects of three FP4 quantization parameters: (i) the weight format, selected from E3M0, E2M1, and E1M2; (ii) the group size, selected from $G\in\{16,32,64,128\}$; and (iii) the scale format, selected from FP32, FP16, E4M3, and E8M0. Each parameter is varied independently to isolate its effect on fault
% resilience.

% Modern LLMs generate each token conditioned on the preceding tokens. Therefore, fault resilience is primarily evaluated using perplexity on language-modeling tasks. Perplexity is the exponentiated average negative log-likelihood per token, with larger values indicating degraded model performance.

% We evaluate Qwen3-0.6B~\cite{yang2025qwen3}, LLaMA-3.1-8B~\cite{grattafiori2024llama}, and Phi3-medium-4k~\cite{abdin2024phi3technicalreporthighly}. Each faulty model is evaluated using 150 samples uniformly drawn from the WikiText-2-raw-v1 validation split~\cite{merity2018scalable}. Each sample uses a sequence length of 128 tokens, and perplexity is computed over all evaluated tokens.

% We additionally evaluate the selected configuration on
% MMLU~\cite{mmlu}, ARC-Easy~\cite{arceasy}, ARC-Challenge~\cite{arcchallenge}, OpenBookQA~\cite{openbookqa}, and PIQA~\cite{piqa}. To assess generalization across modalities, we evaluate LLaVA-1.5-7B~\cite{liu2023llava} and Qwen2.5-VL-7B~\cite{qwen2_5vl} on VQAv2~\cite{Goyal_2017_CVPR} and TextVQA~\cite{singh2019towards}. Accuracy is used for benchmarks involving discrete answer selection.

\subsection{Detailed Analysis of Weight Representation}
\label{app:weight_representation}

\begin{figure}[t]
    \centering
    \includegraphics[width=0.9\linewidth]
    {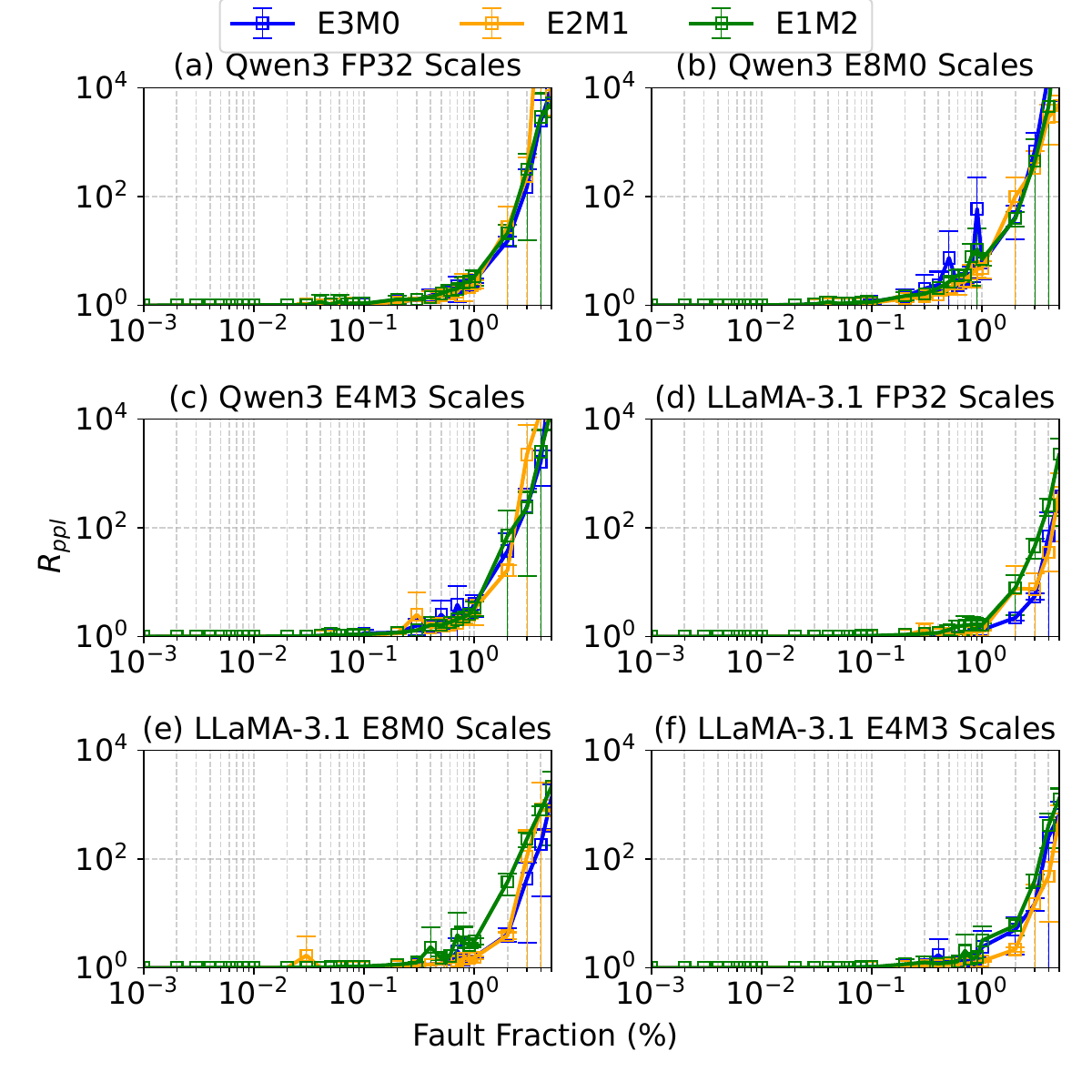}
    \caption{$R_{ppl}$ under faults in FP4 weights with group size
    $G=16$. The results compare E3M0, E2M1, and E1M2 weight formats across
    different models and scale formats.}
    \label{fig:app_fp_weight_faults}
\end{figure}

To isolate the effect of weight representation, we set the group size to $G=16$ and compare E3M0, E2M1, and E1M2 across multiple scale formats. Faults are injected only into the quantized weights. An MSB fault reverses the sign of a weight, producing an additive perturbation whose magnitude depends on the represented value.

Figure~\ref{fig:app_fp_weight_faults} shows that E2M1 consistently produces the lowest mean $R_{ppl}$ across Qwen3-0.6B and LLaMA-3.1-8B. For Qwen3-0.6B with FP32 scales at $f=2\times10^{-3}\%$, E2M1 produces an $R_{ppl}$ of $1.01$, compared with $1.25$ for E3M0 and $2.56$ for E1M2. The same trend is observed with E4M3 and E8M0 scales. E3M0 provides the largest representational range but contains no mantissa bits, resulting in coarse weight values. E1M2 provides finer precision but has a smaller dynamic range, increasing clipping or saturation for weights outside its representable interval. E2M1 provides an intermediate range and retains one mantissa bit, making its representation sufficiently expressive without allowing excessively large fault-induced perturbations.

\subsection{Detailed Analysis of Group Size}
\label{app:group_size}

\begin{figure}[t]
    \centering
    \includegraphics[width=0.9\linewidth]
    {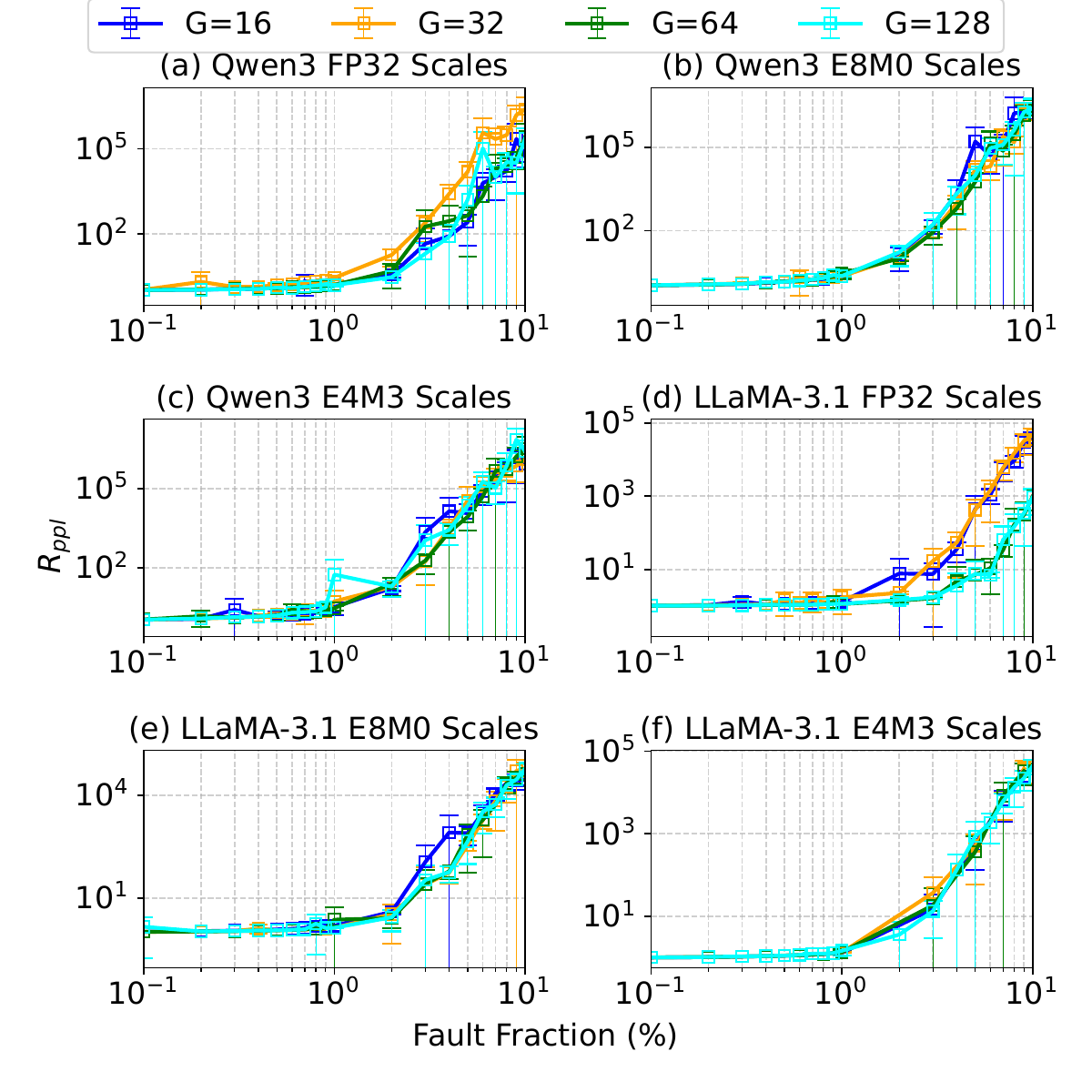}
    \caption{Effect of group size on $R_{ppl}$ under faults in E2M1
    weights. The results compare group sizes
    $G\in\{16,32,64,128\}$ across different models and scale formats.}
    \label{fig:app_fp_group_faults}
\end{figure}

To isolate the effect of grouping, we fix the weight representation to E2M1 and inject faults into the quantized weights while varying $G\in\{16,32,64,128\}$. Experiments are repeated across FP32, E4M3, and E8M0 scale formats.

As shown in Figure~\ref{fig:app_fp_group_faults}, the mean $R_{ppl}$ remains approximately constant across group sizes, but the standard deviation varies considerably. For Qwen3-0.6B with FP32 scales at $f=0.2\%$, the standard deviations are $0.035$, $2.44$, $0.006$, and $0.01$ for group sizes $16$, $32$, $64$, and $128$, respectively. Thus, $G=64$ provides the most consistent behavior across independently sampled fault locations. Although group size does not change the number of weights directly corrupted by a weight fault, it changes the group scales, E2M1 weights, clipping behavior, and reconstructed weight distribution. Consequently, different group sizes produce varying distributions of per-weight error magnitudes and sensitivities across randomly sampled fault locations. The evaluated results indicate that $G=64$ yields the lowest variability for the reported
configuration.

% For small groups, the tensor is divided into many independently scaled regions. Consequently, degradation depends more strongly on the magnitudes and scales of the particular groups affected by faults. Increasing the group size reduces this sensitivity. However, for $G=128$, one scale must represent a wider and more heterogeneous distribution of weights, increasing sensitivity to the location and magnitude of corrupted values. These competing effects explain the improved stability observed at $G=64$.

\subsection{Detailed Analysis of Scale Representation}
\label{app:scale_representation}

\begin{figure}[t]
    \centering
    \includegraphics[width=0.98\linewidth]
    {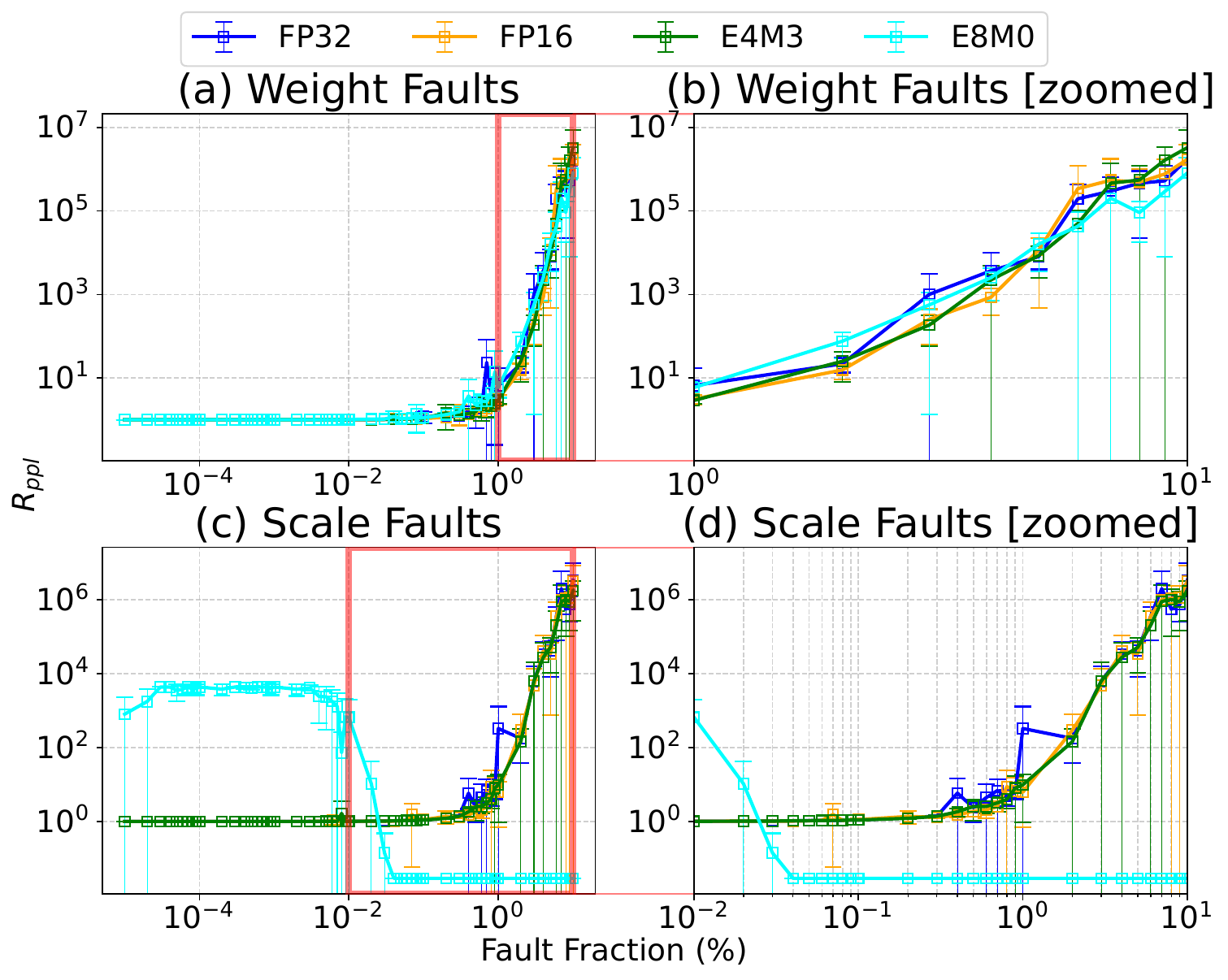}
    \caption{Effect of scale representation on $R_{ppl}$ under faults
    in quantized weights and scaling factors. The results compare FP32,
    FP16, E4M3, and E8M0 scales with E2M1 weights and group size $G=64$.}
    \label{fig:app_fp_scale_faults}
\end{figure}

We evaluate FP32, FP16, E4M3, and E8M0 scales while fixing the weight format to E2M1 and the group size to $G=64$. Faults are independently injected into the quantized weights and scaling factors.

Figure~\ref{fig:app_fp_scale_faults} shows that FP16 provides the lowest fault-induced degradation under both weight and scale faults. Under weight faults at $f=0.5\%$, the mean $R_{ppl}$ is $1.55$ with FP16 scales, compared with $2.02$, $1.57$, and $9.02$ for FP32, E4M3, and E8M0 scales, respectively.

The scale representation affects both fault-free dequantization fidelity and the reconstructed representation exposed to subsequent faults. Under weight faults, changing the scale format changes the stored group scales, E2M1 codes, clipping behavior, and reconstructed weight magnitudes. It therefore changes the distribution of per-weight errors produced by an MSB fault, even though the scales themselves remain uncorrupted. Under scale faults, flipping the sign bit changes a signed scale from $s_k$ to $-s_k$ and therefore reverses the signs of all reconstructed weights sharing that scale. The resulting model-level impact depends on the stored magnitude of $s_k$, the values reconstructed within the group, and the sensitivity of those weights. E4M3 offers compact scale storage but can introduce greater quantization error for outlier-containing groups. FP16 provides greater scale precision and, across the evaluated configurations, produces the lowest or comparable fault-induced degradation. FP32 represents the scales with greater precision, but the resulting quantized codes and reconstructed weight distribution are more sensitive than those obtained with FP16 in these experiments.

% The scale representation affects both dequantization fidelity and the magnitude of fault-induced errors. E4M3 offers a compact representation but has limited precision and range. FP32 provides high precision and a wide range, but its larger representable values can produce greater perturbations when the sign bit is corrupted. FP16 retains substantially greater precision than E4M3 while limiting the representational range and associated error magnitude relative to FP32.

% Scale precision is particularly important because each group scale is determined by its largest-magnitude weights. An inaccurate scale therefore distorts every weight in the group, including both outliers and lower-magnitude values. FP16 preserves these outlier-driven scales more accurately than E4M3 while avoiding the larger fault-induced deviations associated with FP32.

E8M0 exhibits the most severe sensitivity because it represents scales only as powers of two. An MSB fault changes the encoded exponent rather than the sign, producing an exponential change in the scaling factor. Its $R_{ppl}$ reaches $\mathcal{O}(10^{4})$ at a scale-fault fraction of $f=10^{-4}\%$, and NaN/Inf values appear for $f>10^{-3}\%$. Although such numerical exceptions may expose a fault, they can also cause unpredictable execution or system failure when not explicitly handled. E8M0 is therefore unsuitable for safety-critical deployment without additional fault-protection mechanisms.
\section{Detailed Fault-Free Accuracy Results}
\label{app:fault_free_accuracy}

We evaluate fault-free task performance using zero-shot text generation without demonstrations or in-context examples. For all numerical formats of a given model, we use the same tokenizer, benchmark prompts, generation parameters, dataset split, and answer-matching procedure.

For ARC-Easy, ARC-Challenge, and OpenBookQA, each prompt contains the question and labeled candidate choices and requests the option letter. For PIQA, the prompt contains the goal and two candidate solutions and requests the corresponding option number. Generation is performed using greedy decoding with $\texttt{do\_sample=False}$ and a maximum of 10 newly generated tokens. Only tokens generated after the input prompt are decoded and evaluated. ARC-Easy, ARC-Challenge, and OpenBookQA are evaluated on their test splits, whereas PIQA is evaluated on its validation split.

Before matching, generated and reference strings are lowercased, trimmed, and stripped of punctuation. For ARC-Easy, ARC-Challenge, and OpenBookQA, a response is counted as correct when either the correct option label occurs among the first three normalized output tokens or the normalized correct option text occurs in the generated response. PIQA uses the analogous rule based on the correct option number or solution text. MMLU is evaluated over all 57 subjects in the \texttt{cais/mmlu} test split. Each zero-shot prompt contains the subject name, one test question, and four options labeled A--D, with an instruction to return only the answer letter. The prompt is formatted using the model-specific chat template with thinking mode disabled. Inference uses a batch size of one and generates one new token. The prediction is counted as correct only when the decoded token, after removing whitespace, exactly matches the gold option. MMLU accuracy is micro-averaged across all examples from all evaluated subjects. For all discrete-answer benchmarks, accuracy is computed as
\[
\mathrm{Acc}
=
\frac{N_{\mathrm{correct}}}{N_{\mathrm{samples}}}.
\]
WikiText is evaluated separately using token-level perplexity and
does not use generated-answer matching. Since these evaluations produce textual responses rather than computing candidate-answer likelihoods, the reported scores are generative answer-matching accuracies. Their absolute values may differ from those obtained using likelihood-based evaluation, different prompt templates, or evaluation harnesses. We hence use these results primarily for controlled, within-model comparisons among BF16, E4M3, and \textbf{\fram{}}.

% We evaluate fault-free task performance using a zero-shot generative protocol, without demonstrations or in-context examples. For each model and benchmark, inputs are constructed using the corresponding model-specific prompt or chat template together with the benchmark-specific task template. The BF16, E4M3, and \textbf{\fram{}} variants of each model use identical prompts, tokenizers, decoding parameters, and answer-processing rules.

% For benchmarks requiring answer selection, the model generates a textual response rather than directly scoring the candidate options. The generated output is evaluated using deterministic benchmark-specific answer extraction, normalization, and text matching against the reference answer or correct option. WikiText is evaluated separately using token-level perplexity. Since the reported accuracies depend on the prompt templates, generated output, and matching procedure, their absolute values may differ from results obtained using likelihood-based evaluation or other standardized harnesses. We therefore use them primarily for controlled, within-model comparisons among BF16, E4M3, and \textbf{\fram{}}.

\subsection{Language-Model Results}
\label{app:fault_free_llm}

\begin{table*}[t]
\centering
\caption{Fault-free LLM performance under zero-shot generative evaluation.}
\label{tab:baseline_results_llm}
% \renewcommand{\arraystretch}{1.2}
% \resizebox{\linewidth}{!}{%
\begin{tabular}{l l cccccc}
\toprule
\textbf{Model} & \textbf{Format} & MMLU & WikiText & ARC-E &
ARC-C & OBQA & PIQA \\
\midrule
\multirow{3}{*}{Qwen3-0.6B}
& BF16 & 47.10$\%$ & 24.69 & 78.70$\%$ & 61.35$\%$ &
58.20$\%$ & 50.16$\%$ \\
& E4M3 & 20.23$\%$ & 35.30 & 52.36$\%$ & 41.30$\%$ &
37.60$\%$ & 49.08$\%$ \\
& \fram{} & 33.56$\%$ & 29.26 & 74.33$\%$ & 55.55$\%$ &
50.20$\%$ & 49.51$\%$ \\
\midrule
\multirow{3}{*}{LLaMA-3.1-8B}
& BF16 & 60.62$\%$ & 16.71 & 92.55$\%$ & 82.25$\%$ &
81.40$\%$ & 74.21$\%$ \\
& E4M3 & 57.08$\%$ & 18.77 & 90.91$\%$ & 77.73$\%$ &
76.80$\%$ & 68.12$\%$ \\
& \fram{} & 56.26$\%$ & 17.78 & 91.08$\%$ & 78.67$\%$ &
77.80$\%$ & 71.87$\%$ \\
\midrule
\multirow{3}{*}{Phi3-medium-4k}
& BF16 & 76.22$\%$ & 6.15 & 85.48$\%$ & 77.73$\%$ &
77.40$\%$ & 28.45$\%$ \\
& E4M3 & 74.29$\%$ & 8.35 & 54.80$\%$ & 53.07$\%$ &
57.80$\%$ & 16.05$\%$ \\
& \fram{} & 75.08$\%$ & 7.59 & 94.02$\%$ & 87.20$\%$ &
84.60$\%$ & 22.74$\%$ \\
\bottomrule
\end{tabular}%
% }
\end{table*}

Table~\ref{tab:baseline_results_llm} compares \textbf{\fram{}} with BF16 and conventional FP4 quantization using E2M1 weights, E4M3 scales, and $G=64$. Since all numerical formats of a given model use identical prompts, decoding settings, and answer-matching rules, the results provide a controlled comparison of quantization-induced performance changes.

Across the evaluated models, \textbf{\fram{}} generally improves fault-free performance over the E4M3 baseline. For Qwen3-0.6B, \textbf{\fram{}} reduces WikiText perplexity from $35.30$ to $29.26$. It also improves MMLU accuracy from $20.23\%$ to $33.56\%$, ARC-E from $52.36\%$ to $74.33\%$, ARC-C from $41.30\%$ to $55.55\%$, and OpenBookQA from $37.60\%$ to $50.20\%$. For LLaMA-3.1-8B, \textbf{\fram{}} reduces WikiText perplexity from $18.77$ to $17.78$ and improves ARC-C, OpenBookQA, and PIQA accuracy from $77.73\%$, $76.80\%$, and $68.12\%$ to $78.67\%$, $77.80\%$, and $71.87\%$, respectively. Its MMLU accuracy is slightly lower than that of the E4M3 baseline, indicating that the effect is benchmark-dependent.

Compared with E4M3 scaling, \textbf{\fram{}} reduces WikiText perplexity from $8.35$ to $7.59$ and improves ARC-E, ARC-C, and OpenBookQA accuracy from $54.80\%$, $53.07\%$, and $57.80\%$ to $94.02\%$, $87.20\%$, and $84.60\%$, respectively. These values are specific to the zero-shot generative protocol used in this work. Since answer-matching accuracy can depend on both the selected answer and its generated form, we interpret the results as controlled within-model comparisons. All assessments use identical prompts and decoding parameters. These improvements are consistent with selective FP16 scaling reducing scale-quantization error in outlier-containing groups. Since each group scale affects all weights in the group, improved representation of outlier-driven scales also reduces distortion among lower-magnitude weights. Uniform FP16 scaling may further improve fault-free quantization fidelity; however, it does not provide the same fault-resilience behavior as \textbf{\fram{}}, as per Section~\ref{subsec:ablation}.

\subsection{Vision-Language Model Results}
\label{app:fault_free_vlm}

\begin{table}[t]
\centering
\caption{\small Fault-free VLM task accuracy under zero-shot generative evaluation. VQAv2 uses binary normalized answer matching against the human reference answers, whereas TextVQA uses normalized human consensus scoring.}
\label{tab:baseline_results_vlm}
% \renewcommand{\arraystretch}{1.2}
% \resizebox{\linewidth}{!}{%
\begingroup
\setlength{\tabcolsep}{1mm}

\begin{tabular}{l ccc ccc}
\toprule
\multirow{2}{*}{\textbf{\small Dataset}} &
% \multirow{2}{*}{\textbf{\small Metric}} &
\multicolumn{3}{c}{\textbf{\small LLaVA-1.5-7B}} &
\multicolumn{3}{c}{\textbf{\small Qwen2.5-VL-7B}} \\
% \cmidrule(lr){3-5}
\cmidrule(lr){2-4}
% \cmidrule(lr){6-8}
\cmidrule(lr){5-7}
& \small BF16 & \small E4M3 & \small \fram{} & \small BF16 & \small E4M3 & \fram{} \\
\midrule
\small VQAv2 & %Accuracy (\%) &
\small 78.50 & \small 74.80 & \small 75.90 &
\small 77.75 & \small 74.95 & \small 74.80 \\
\small TextVQA & %Accuracy (\%) &
\small 58.20 & \small 45.77 & \small 47.45 &
\small 87.56 & \small 86.52 & \small 87.22 \\
\bottomrule
\end{tabular}%
\endgroup
% }
\end{table}

We evaluate the VLMs using zero-shot generative inference. For all assessments of a given model, the same images, questions, processor, chat template, generation parameters, sample order, and answer-scoring procedure are used.

For VQAv2, we evaluate the first $1000$ examples obtained from the streamed validation split of \texttt{HuggingFaceM4/VQAv2}. Each input contains the image and the corresponding question and is formatted using the model-specific chat template. Generation uses greedy decoding with $\texttt{do\_sample=False}$ and a maximum of $64$ newly generated tokens. Only tokens generated after the input prompt are decoded. The VQAv2 prediction and each human reference answer are lowercased, trimmed, and stripped of punctuation. A sample is counted as correct when the normalized prediction contains at least one normalized reference answer or is contained within one of the reference answers. The reported VQAv2 metric is therefore binary normalized answer-matching accuracy:
\[
\mathrm{Acc}_{\mathrm{VQAv2}}
=
\frac{1}{N}
\sum_{i=1}^{N}
\mathbb{1}
\left[
\exists a\in\mathcal{A}_i:
\operatorname{Match}(\hat a_i,a)
\right].
\]

For TextVQA, we use the validation split in a zero-shot setting ($n_{\mathrm{shots}}=0$). Each prompt contains the image and question followed by an instruction to answer with a short phrase or single word. The prompt is formatted using the model-specific chat template and its associated vision-processing pipeline. Generation uses greedy decoding with $\texttt{do\_sample=False}$ and a maximum of $32$ newly generated tokens. TextVQA predictions and reference answers are lowercased, stripped of punctuation, and normalized for repeated whitespace. The per-sample score is
\[
\mathrm{Score}_i
=
\min\left(
\frac{1}{3}
\sum_{a\in\mathcal{A}_i}
\mathbb{1}
\left[
\operatorname{norm}(\hat a_i)
=
\operatorname{norm}(a)
\right],
1
\right),
\]
and the reported TextVQA accuracy is the mean score over the evaluated samples. For both benchmarks, the same evaluation subset and scoring procedure are applied to quantization with BF16 scales, E4M3 scales, and \textbf{\fram{}}.

Table~\ref{tab:baseline_results_vlm} reports fault-free task-level model accuracy under zero-shot generative evaluation. For each model and benchmark, the BF16, E4M3, and \textbf{\fram{}} variants use identical visual inputs, prompt templates, decoding settings, and answer-scoring rules. For LLaVA-1.5-7B, \textbf{\fram{}} improves VQAv2 accuracy from $74.80\%$ to $75.90\%$ and TextVQA accuracy from $45.77\%$ to $47.45\%$ compared with E4M3 scaling. For Qwen2.5-VL-7B, \textbf{\fram{}} improves TextVQA accuracy from $86.52\%$ to $87.22\%$, approaching the BF16 result of $87.56\%$. Its VQAv2 accuracy remains comparable to the E4M3 baseline. These results provide controlled within-model comparisons of task-level accuracy.

\subsection{Application-Level Performance under Faults} 
\label{app:faulted_application_performance} 

We further evaluate whether the fault resilience of \textbf{\fram{}} translates into meaningful application-level functionality. For this experiment, faults are injected into $2\%$ of the quantized weights of LLaMA-3.1-8B, corresponding to approximately $1.6\times10^{8}$ corrupted weights. We compare \textbf{\fram{}} against the corresponding FP4 configuration using uniformly assigned E4M3 scales. Under these severe fault conditions, \textbf{\fram{}} achieves a WikiText perplexity of $39.45$, whereas the E4M3 baseline reaches $2016.91$.

For the downstream generative tasks, model outputs are evaluated using token-overlap F1 after text normalization. Although the prompts request concise answers, the models frequently generate explanatory responses, for which direct string matching can incorrectly mark a semantically correct response as incorrect. We therefore compute token overlap between the generated response and the reference answer for SQuAD and OpenBookQA, and the full reference solution for GSM8K. This metric is used to assess retained response content under faults and not  benchmark accuracy.

On SQuAD, \textbf{\fram{}} achieves an F1 score of $41.45\%$, compared with $9.63\%$ for E4M3 scaling. It also achieves token-overlap F1 scores of $18.31\%$ and $13.59\%$ on GSM8K and OpenBookQA, respectively, compared with $10.30\%$ and $3.35\%$ for the E4M3 baseline. Thus, the gains are not limited to language-modeling perplexity but extend to the retained content of responses on question-answering, reasoning, and knowledge-based tasks. The improvement are consistent with FP16 scales reducing quantization error in \textbf{\fram{}}. Non-outlier rows retain compact E4M3 scales, whereas outlier-containing rows use FP16 scales and finer groups. Although faults are injected into the quantized weights rather than the scales, the scale format and group size selected during quantization determine the E2M1 codes and reconstructed weight magnitudes exposed to those faults. FP16 scaling reduces scale-quantization distortion in outlier-containing groups, while finer grouping limits the influence of extreme values during scale computation. Together, these choices produce a weight representation that is less sensitive faults than using uniform E4M3 scaling.

\begin{tcolorbox}[ colback=green!5, colframe=black, title=Example 1: Question Answering ] 
\textbf{Prompt:} What is the capital of France? 

\medskip \textbf{\fram{} Output:} The city of Paris. 

\medskip \textbf{E4M3 Output:} 
The answer is not 16 or 15.5 or 14.5. 
\end{tcolorbox} 

\begin{tcolorbox}[ colback=blue!5, colframe=black, title=Example 2: Code Generation ] 
\textbf{Prompt:} Write a Python function that computes the factorial of a number. 

\medskip \textbf{\fram{} Output:} 
\begin{verbatim} 
import math 
def compute_factorial(n): 
    return math.factorial(n) 
\end{verbatim} 

\medskip \textbf{E4M3 Output:} It would be nice to include the precise measurements into a specific destination cache... 
\end{tcolorbox} 

Together, the quantitative and qualitative results demonstrate that \textbf{\fram{}} preserves useful application-level behavior at fault fractions that render conventional FP4 quantization with uniform E4M3 scales largely unusable.

\subsection{Detailed Comparison with ECC} \label{app:ecc_comparison} 

We compare \textbf{\fram{}} against two conventional ECC baselines: independent weight-level Hamming protection and word-level SECDED protection. These approaches provide resilience through fundamentally different mechanisms. ECC adds redundant parity information to detect and correct corrupted bits, whereas \textbf{\fram{}} modifies the quantized representation to reduce the application-level impact of uncorrected faults. For both ECC baselines, the group scaling factors are stored using the fault-resilient SERA-Float format~\cite{mishra2025sera}. SERA-Float preserves the bit width of the original floating-point representation and therefore introduces no additional scale-storage cost.

For all comparisons, storage overhead is measured relative to a conventional FP4 representation using E2M1 weights, 8-bit E4M3
scales, and $G=64$. Its storage requirement is
\[
B_{\mathrm{base}}=4N_W+8N_S,
% \label{eq:ecc_base_storage}
\]
where $N_W$ and $N_S$ denote the numbers of quantized weights and group scales, respectively.

\subsubsection{Weight-Level ECC Overhead}

\begin{table}[b]
\centering
\caption{Total storage overhead relative to E2M1 weights with 8-bit E4M3 scales and $G=64$. The \textbf{\fram{}} values include mixed-precision scale storage and the row-wise mask, whereas the ECC values include weight-level parity bits.}
\label{tab:bits_comparison}

\begingroup

\begin{tabular}{lcc}
\toprule
\textbf{Model}
& \textbf{ECC}
& \textbf{\fram{}} \\
\midrule
Qwen3-0.6B
& 72.72\%
& 0.902\% \\

LLaMA-3.1
& 72.72\%
& 0.924\% \\

Phi3-med
& 72.72\%
& 0.710\% \\

LLaVA-7B
& 72.72\%
& 0.818\% \\

Qwen2.5-VL
& 72.72\%
& 1.176\% \\
\bottomrule
\end{tabular}

\endgroup
\end{table}

% \begin{table}[t]
% \centering
% \caption{\small Total storage overhead relative to E2M1 weights with 8-bit E4M3 scales and $G=64$. The \textbf{\fram{}} values include mixed-precision scale storage and the row-wise mask, whereas the ECC values include weight-level parity bits.}
% \label{tab:bits_comparison}
% % \renewcommand{\arraystretch}{1.2}
% % \resizebox{\linewidth}{!}{%
% \begingroup
% \setlength{\tabcolsep}{1mm}

% \begin{tabular}{lccccc}
% \toprule
% \textbf{\small Method}
% & \textbf{\small Qwen3-0.6B}
% & \textbf{\small LLaMA-3.1}
% & \textbf{\small Phi3-med}
% & \textbf{\small LLaVA-7B}
% & \textbf{\small Qwen2.5-VL} \\
% \midrule
% \small ECC
% & \small 72.72\%
% & \small 72.72\%
% & \small 72.72\%
% & \small 72.72\%
% & \small 72.72\% \\
% \small \textbf{\fram{}}
% & \small 0.902\%
% & \small 0.924\%
% & \small 0.710\%
% & \small 0.818\%
% & \small 1.176\% \\
% \bottomrule
% \end{tabular}%
% \endgroup

% \end{table}

The total storage requirement of \textbf{\fram{}} is
\[
B_{\mathrm{\fram{}}} = 4N_W +8N_{S,\mathrm{E4M3}} +16N_{S,\mathrm{FP16}} +N_M,
% \label{eq:resfp4_storage}
\]

where $N_{S,\mathrm{E4M3}}$ and $N_{S,\mathrm{FP16}}$ denote the numbers of E4M3 and FP16 scales, respectively, and $N_M$ is the number of row-wise mask bits. Its overhead is calculated as
\[
\mathrm{OH}_{\mathrm{\fram{}}} = \frac{B_{\mathrm{\fram{}}}-B_{\mathrm{base}}} {B_{\mathrm{base}}} \times100\%.
% \label{eq:resfp4_overhead}
\]

Although outlier rows use FP16 scales and a smaller group size, their limited population keeps the overhead below $1.2\%$ for every evaluated model at the selected threshold $\tau=6$.

For the weight-level ECC baseline, each 4-bit FP4 weight is protected independently using three Hamming parity bits, while the 8-bit group scales are encoded using the bit-width-preserving SERA-Float format. The resulting overhead is
\[
\mathrm{OH}_{\mathrm{W\text{-}ECC}} = \frac{3N_W}{4N_W+8N_S} \times100\%.
% \label{eq:weight_ecc_overhead}
\]

With one 8-bit scale per $64$ weights, this becomes
\[
\mathrm{OH}_{\mathrm{W\text{-}ECC}}
=
\frac{3}{4+8/64}\times100\%
=
72.72\%.
\]

Since both the parity storage and baseline representation scale approximately proportionally with the number of weights, this overhead remains nearly constant across models. In contrast, the overhead of \textbf{\fram{}} depends on the model-specific fraction of outlier rows. As shown in Table~\ref{tab:bits_comparison}, it ranges from $0.710\%$ for Phi3-medium-4k to $1.176\%$ for Qwen2.5-VL-7B. Thus, \textbf{\fram{}} provides representation-level fault resilience at a substantially lower storage cost than independently protecting every FP4 weight.

\subsubsection{Word-Level SECDED Overhead}

\begin{table}[t]
\centering
\caption{SECDED storage overhead normalized by the corresponding
FP4 dataword and its amortized 8-bit scale storage for $G=64$.}
\label{tab:secded_overhead}
\renewcommand{\arraystretch}{1.15}
\begin{tabular}{c|c|c|c}
\hline
\textbf{Dataword}
& \textbf{\# Weights/Word}
& \textbf{Parity Bits}
& \textbf{Overhead} \\
\hline
4-bit  & 1  & 4-bit & 96.96\% \\
8-bit  & 2  & 5-bit & 60.60\% \\
16-bit & 4  & 6-bit & 36.36\% \\
32-bit & 8  & 7-bit & 21.21\% \\
64-bit & 16 & 8-bit & 12.12\% \\
\hline
\end{tabular}
\end{table}

We further compare \textbf{\fram{}} with word-level SECDED for Qwen3-0.6B quantized using E2M1 weights, E4M3 scales, and $G=64$. Multiple FP4 weights are packed into each dataword before SECDED encoding, while the group scales are stored using the SERA-Float format that preserves the bit-width of the floating-point scale.

For a $D$-bit dataword containing $D/4$ FP4 weights, let $r(D)$ denote the number of SECDED parity bits. The dataword corresponds to an amortized share of the 8-bit scale storage equal to
\[
\frac{D}{4}\frac{8}{64}
=
\frac{D}{32}
\]
bits. The reported SECDED overhead is therefore
\[
\mathrm{OH}_{\mathrm{SECDED}}(D)
=
\frac{r(D)}
     {D+D/32}
\times100\%.
% \label{eq:secded_overhead}
\]
For example, a 32-bit dataword uses seven parity bits and corresponds to one amortized scale bit, resulting in
\[
\mathrm{OH}_{\mathrm{SECDED}}(32)
=
\frac{7}{32+1}\times100\%
=
21.21\%.
\]

As shown in Table~\ref{tab:secded_overhead}, packing more FP4 weights into each protected dataword reduces the storage overhead. Protecting one 4-bit weight independently incurs $96.96\%$ overhead, whereas packing sixteen FP4 weights into a 64-bit dataword reduces it to $12.12\%$. Larger datawords, however, require packing, codeword generation, syndrome decoding, and extraction of the individual FP4 values. They can also produce irregular codeword widths; for example, protecting an 8-bit dataword containing two FP4 weights produces a 13-bit codeword, which does not naturally align with byte-oriented storage.

In comparison, \textbf{\fram{}} incurs a total storage overhead of $0.902\%$ for Qwen3-0.6B and requires neither parity storage for its weight array nor ECC encoding and syndrome decoding. In the SECDED calculation, the numerator contains the added parity bits, while the denominator includes both the FP4 dataword and its amortized share of scale storage. SERA-Float introduces no additional storage because it preserves the original scale-format bit width.

\subsubsection{SECDED Fault Coverage}

\begin{figure}[t]
\centering
\includegraphics[width=0.95\linewidth]
{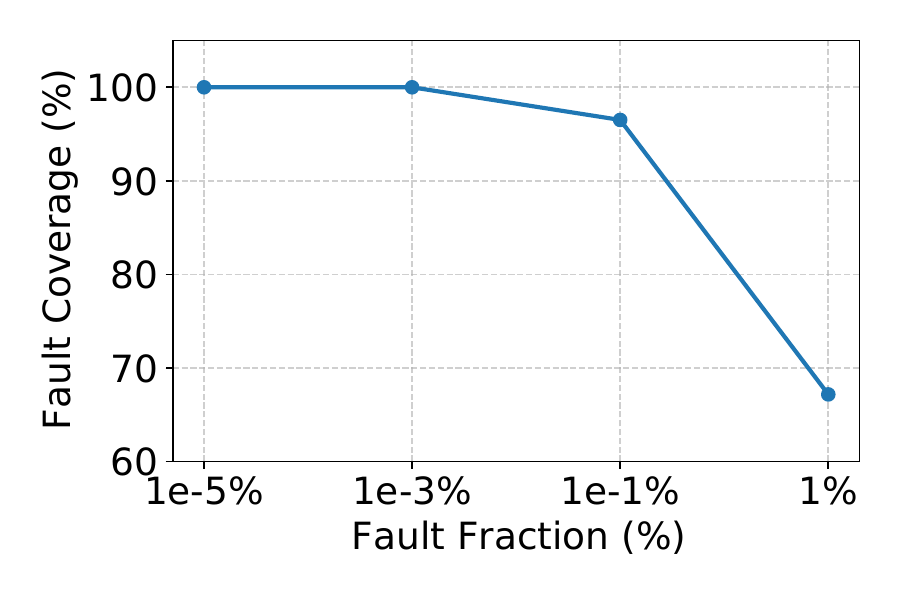}
\caption{Fault coverage of 32-bit-word SECDED for packed FP4
weights.}
\label{fig:app_fault_coverage}
\end{figure}

For the SECDED experiments, FP4 weights are first packed into datawords and encoded as SECDED codewords. Consistent with the fault model used throughout this work, each injected fault flips the codeword bit corresponding to the MSB of a selected FP4 weight. Consequently, multiple faulty FP4 weights packed into the same codeword produce a multi-bit codeword error. The group scales remain encoded in the bit-width-preserving SERA-Float format.

Figure~\ref{fig:app_fault_coverage} reports SECDED fault coverage, defined as the fraction of corrupted codewords for which the original dataword is successfully restored. For 32-bit datawords containing eight FP4 weights, SECDED provides nearly complete coverage at low fault fractions because most affected codewords contain only one corrupted bit. As the fault fraction increases, multiple selected weight MSBs are more likely to occur within the same codeword. SECDED corrects a single-bit error but does not correct double-bit or higher-order errors. In our evaluation, such uncorrectable codewords are not corrected. Their corrupted datawords are forwarded to the inference pipeline. Under this no-recovery policy, SECDED coverage decreases to $67.18\%$ at a $1\%$ fault fraction. Fault coverage is not directly applicable to \textbf{\fram{}} because it neither detects faults nor reconstructs the original data. Instead, it reduces the model-level effect of corrupted parameters through outlier-aware grouping and heterogeneous scale assignment. The coverage results therefore distinguish explicit bit correction from representation-level fault resilience rather than treating the two approaches as equivalent mechanisms.

\subsubsection{Model Performance with SECDED}

\begin{figure}[t]
\centering
\includegraphics[width=0.95\linewidth]
{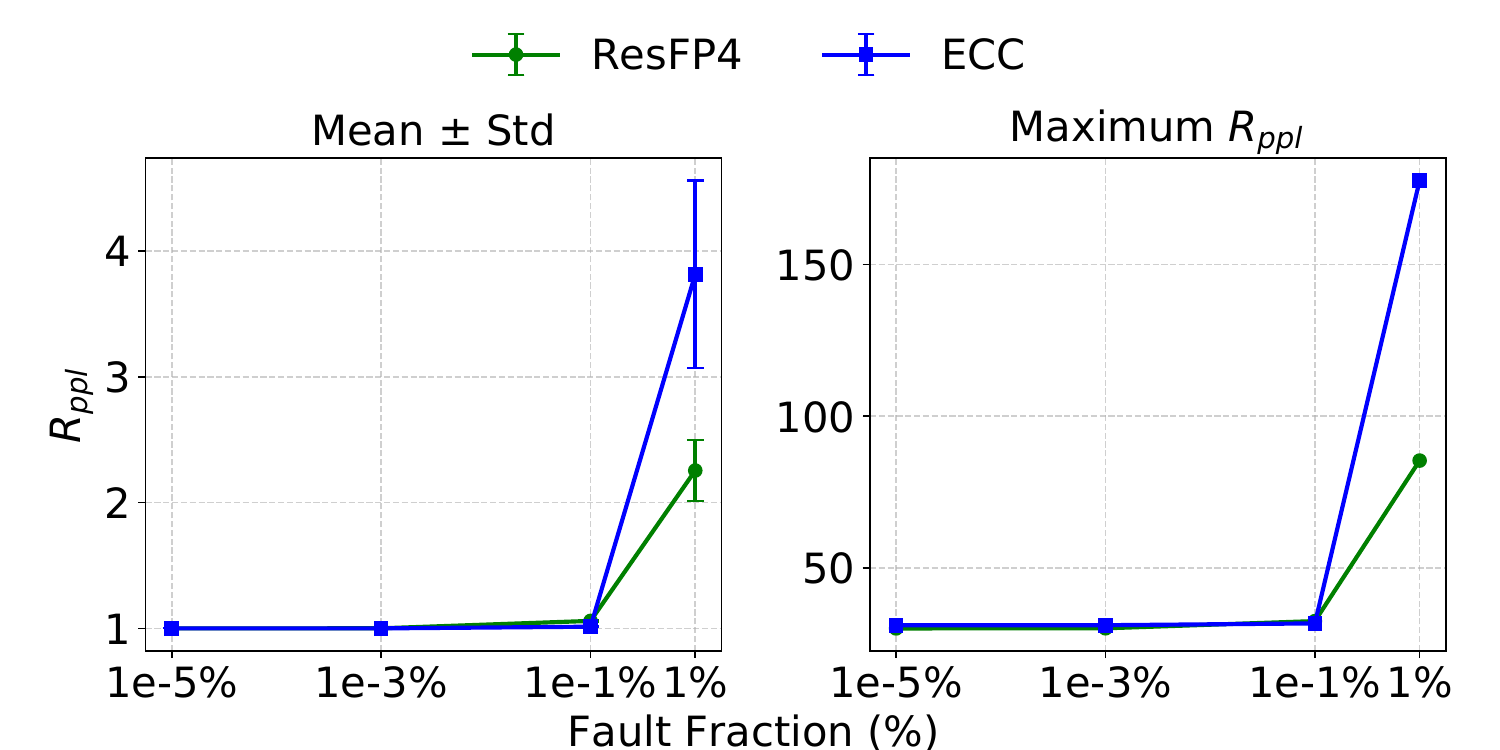}
\caption{Perplexity comparison between \textbf{\fram{}} and
32-bit-word SECDED-protected FP4 quantization. Uncorrectable
multi-bit codewords are forwarded to inference without correction.}
\label{fig:app_ecc_performance}
\end{figure}

Figure~\ref{fig:app_ecc_performance} compares Qwen3-0.6B quantized using \textbf{\fram{}} with a conventional E2M1 model using E4M3 scales, $G=64$, and 32-bit-word SECDED protection. The SECDED model packs eight FP4 weights into each dataword, protects the resulting codeword with seven parity bits, and stores the group scales in the bit-width-preserving SERA-Float format. Single-bit codeword errors are corrected before inference. When two or more weight MSBs are corrupted within the same codeword, the error is not corrected, and the resulting corrupted dataword is passed to the model. 

At a $1\%$ weight-fault fraction, \textbf{\fram{}} achieves an absolute perplexity of $65.83$, compared with $134.49$ for the SECDED-protected model. At high fault fractions, the probability of multiple corrupted bits within a codeword increases, leaving more uncorrected weight errors in the SECDED model. These residual errors produce greater application-level degradation under the evaluated no-recovery policy. \textbf{\fram{}} does not correct the corrupted weights, but its outlier-aware quantized representation reduces their effect on model behavior. Thus, under the evaluated fault model and uncorrectable-error policy, \textbf{\fram{}} achieves lower perplexity with substantially lower total storage overhead: $0.902\%$ for Qwen3-0.6B, compared with $21.21\%$ for 32-bit-word SECDED. The SECDED value is normalized by the combined FP4 weight and amortized scale storage, while SERA-Float introduces no additional bits because it preserves the original scale-format width.

\end{document}